\documentclass[preprint,10pt,a4paper]{elsarticle}
\ifdefined\pdfminorversion\pdfminorversion=7\fi
\usepackage{geometry}
\usepackage{amsmath,amssymb,txfonts}
\usepackage{bm}
\usepackage{booktabs,array,graphicx}
\usepackage{setspace}
\usepackage{float}

\usepackage{caption}
\usepackage{etoolbox}
\usepackage[hidelinks,unicode,pdfversion=1.7]{hyperref}
\makeatletter
\let\ps@pprintTitle\ps@plain
\patchcmd{\pprintMaketitle}{\Large\@title}{\fontsize{16}{19}\selectfont\@title}{}{}
\patchcmd{\pprintMaketitle}{\normalsize\elsauthors}{\fontsize{10}{12}\selectfont\elsauthors}{}{}
\patchcmd{\pprintMaketitle}{\elsaddress\par\vskip36pt}{\elsaddress\par\vskip12pt}{}{}
\renewcommand\footnotesize{\@setfontsize\footnotesize{8}{10}}
\makeatother
\DeclareCaptionFont{prcaption}{\fontsize{8}{10}\selectfont}
\allowdisplaybreaks[1]
\newcommand{\lead}[1]{\par\noindent\textbf{#1}\hspace{0.5em}\ignorespaces}
\usepackage{xcolor}

\biboptions{numbers,sort&compress} 

\begin{document}
\hypersetup{pdfauthor={Bingyang Wang, Jiazuo Yu, Lihe Zhang, Huchuan Lu, You He},pdftitle={Controlled Historical Identity Reasoning for RGB--Infrared Multi-Object Tracking}}
\begin{frontmatter}
\title{Controlled Historical Identity Reasoning for\\RGB--Infrared Multi-Object Tracking}
\author[dlut]{Bingyang Wang}
\ead{22109095@mail.dlut.edu.cn}
\author[dlut]{Jiazuo Yu}
\ead{yujiazuo@mail.dlut.edu.cn}
\author[dlut]{Lihe Zhang}
\ead{zhanglihe@dlut.edu.cn}
\author[dlut]{Huchuan Lu\corref{cor1}}
\ead{lhchuan@dlut.edu.cn}
\author[tsinghua]{You He}
\ead{heyou@mail.tsinghua.edu.cn}
\cortext[cor1]{Corresponding author.}
\address[dlut]{School of Information and Communication Engineering, Dalian University of Technology, Dalian 116024, China}
\address[tsinghua]{Department of Electronic Engineering, Tsinghua University, Beijing 100084, China}
\begin{abstract}

Recent RGB--infrared multi-object tracking (RGB-IR MOT) methods have improved identity association through cross-modal appearance modeling. However, the ability of historical appearance to distinguish identities does not by itself justify revising an association, and informative evidence may become inaccessible when its motion track retires. History can therefore disrupt well-supported matches while failing to reconnect identities after interruptions. We therefore propose CHIR-MOT, a controlled historical identity reasoning framework that regulates where historical evidence intervenes, whether its proposed changes are accepted, and how long identity evidence remains accessible. Historical appearance is organized to support identity continuation across successive motion tracks, separating the persistence of identity evidence from the lifetime of its motion carrier. Trajectory-conditioned discrimination resolves competing identity continuations while preserving reliable base matches, and cross-branch support determines whether a historical proposal may revise the base assignment; unsupported coupled changes are jointly restored. After track retirement, identity information remains stored in multimodal, quality-aware appearance prototypes; when a target reappears, multi-prototype retrieval and pre-output identity confirmation reconnect the newly initialized track with its historical identity. Across VT-MOT and UniRTL with two detection sources, CHIR-MOT reuses the detection results and ReID weights of the corresponding SOTA method, further improving HOTA by 1.781--3.153 points and IDF1 by 2.494--5.837 points. An efficient implementation further combines conflict-driven routing, historical computation reuse, and vectorized execution, achieving 2.43 times the tracking-pipeline throughput of the standard implementation while maintaining nearly unchanged tracking accuracy. Code will be released upon acceptance.

\end{abstract}
\end{frontmatter}
\thispagestyle{plain}

\section{Introduction}
\label{sec:introduction}

RGB--infrared multi-object tracking (RGB-IR MOT) exploits complementary visible and thermal observations to preserve target identities under challenging illumination and visual degradation \cite{ref1,ref2}. Online trackers link detections to trajectories through motion prediction, appearance comparison, or detector-based state propagation \cite{ref35,ref4,ref41}. In RGB-IR MOT, recent methods strengthen appearance evidence through cross-modal interaction, feature fusion, and reliability-aware modeling \cite{ref1,ref2,ref30,ref57}. For example, RCA-MOT maintains jointly accessible RGB-specific, infrared-specific, and fused representations and regulates their use according to observation reliability \cite{ref3}. These advances improve appearance evidence in both current observations and track memory. However, accumulating history does not automatically ensure reliable identity continuation: mixed observations may reinforce incorrect matches, while track retirement can exclude still-discriminative evidence from identifying returning targets. A tracker therefore needs to determine how history should distinguish current targets, when its proposed changes should be accepted, and how long identity evidence should remain available.

\begin{figure}[!htbp]
\centering
\includegraphics[width=0.68\linewidth,height=0.60\textheight,keepaspectratio]{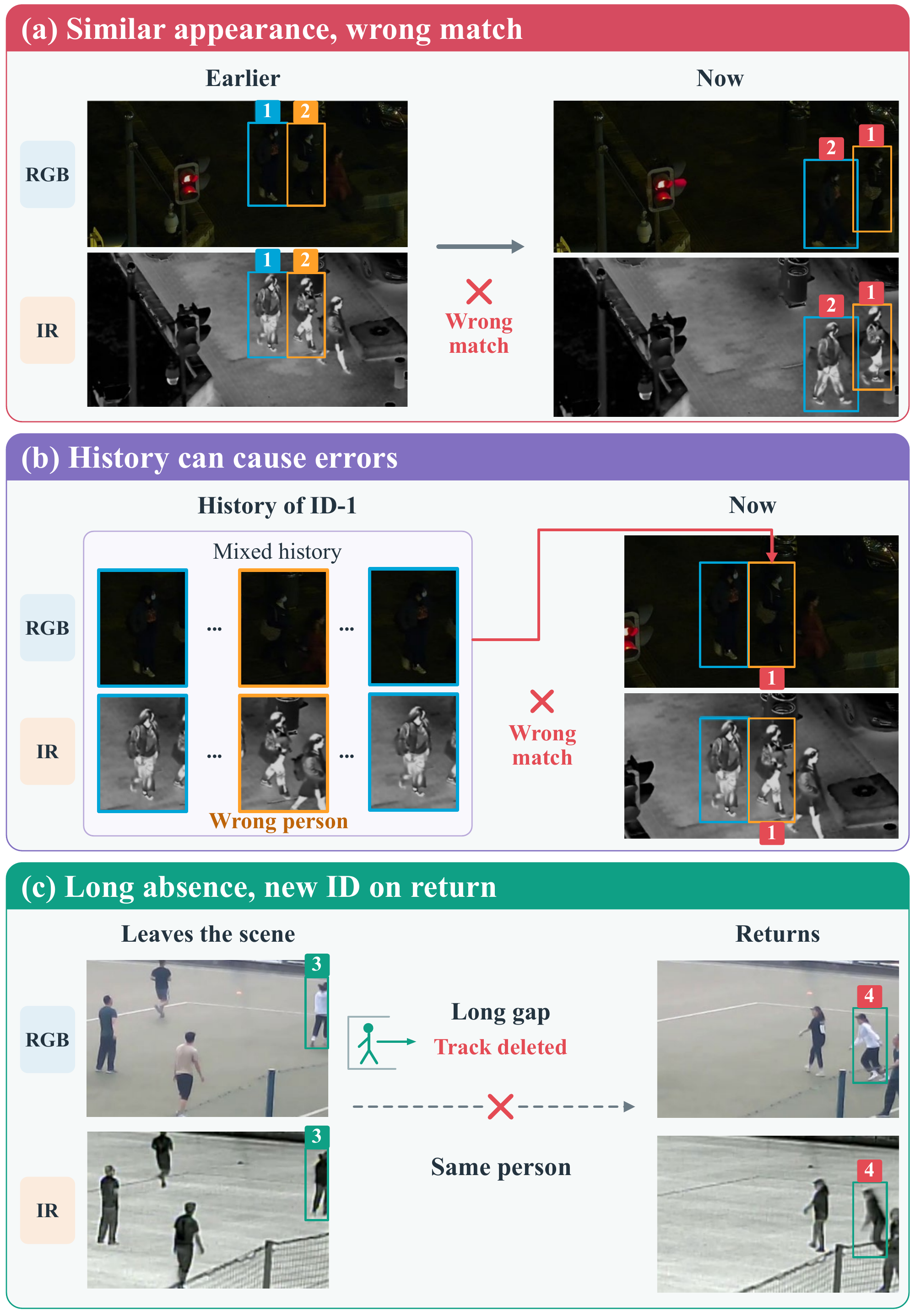}
\caption{Illustrations of three identity-continuity failures motivating controlled historical identity reasoning. (a) Similar appearances cause incorrect associations and exchanged output identities. (b) Observations from another target contaminate an identity history and mislead the current association. (c) After a prolonged absence, the old track is deleted and the returning target receives a new ID. The same box color denotes the same person; numbers denote illustrative tracker output IDs.}
\label{fig:1}
\end{figure}

Despite advances in appearance modeling, links between current observations and historical identities can still fail because of ambiguous comparisons, misleading evidence, and track interruption. Specifically, (1) existing appearance comparisons may not sufficiently distinguish competing identities. As illustrated in Fig.~\ref{fig:1}(a), targets with similar appearances can be associated incorrectly, causing their established identities to be exchanged. A general appearance metric may assign similar costs to these candidates without emphasizing the differences that distinguish them in the current scene. (2) Accumulated history may favor an incorrect identity. Fig.~\ref{fig:1}(b) illustrates how observations from another target can enter an identity history and misdirect the current association; outdated observations can likewise lose their representativeness. Allowing such evidence to revise associations may replace well-supported identity links with incorrect correspondences. (3) Motion-track retirement can break identity links that appearance could still support. In Fig.~\ref{fig:1}(c), a target leaves the scene for a prolonged period and its old track is deleted. When the target reappears, it receives a new identity because the original identity is no longer among the regular association candidates, even though its retained appearance may remain informative. Together, these failures show that historical appearance should be assessed by its ability to support correct and persistent identity links; a strong similarity response alone does not ensure identity continuation.

Maintaining these links requires coordinated control over the discriminative role, decision influence, and continued availability of historical identity evidence. Specifically, (1) historical differences should be used in the context of current identity competition. Additional discrimination should focus on unresolved correspondences while preserving base matches already supported by sufficient evidence. (2) History-induced changes should be accepted only with adequate support. Their departures from base correspondences must be identified and verified before track states are updated, while coupled decisions must remain consistent with one-to-one matching. (3) Identity evidence should remain accessible when interrupted observations invalidate motion predictions. Its retention should reflect its value for recognizing returning targets, allowing newly initialized motion tracks to continue existing identities. We refer to this coordinated treatment as controlled historical identity reasoning: organizing historical appearance around the establishment, verification, and maintenance of identity links over time.

Accordingly, we propose CHIR-MOT, a controlled historical identity reasoning framework for RGB-IR MOT. Specifically, (1) History-Discriminative Association (HDA) protects well-supported base matches and proposes residual associations using historical discrimination from the RGB, infrared, and fused branches. (2) Cross-Branch Intervention Verification (CIV) identifies history-induced changes against a base assignment computed from the same pre-association state, then uses cross-branch support to accept them or jointly restore the base assignment within affected matching components. (3) Long-Term Identity Continuation (LIC) retains appearance prototypes constructed from multimodal information and observation quality after an old track retires. When a target reappears and a new track is initialized, multi-prototype retrieval, cross-branch agreement, and identity confirmation before first output determine whether it inherits the historical ID, while preserving its newly initialized motion state. Together, these mechanisms use history to distinguish competing identities, verify correspondence changes, and maintain identity links beyond the lifetime of individual motion tracks. All mechanisms operate at inference time using existing ReID weights. Across VT-MOT and UniRTL with two detection sources, CHIR-MOT reuses the detection results and ReID weights of the corresponding SOTA method, further improving HOTA by 1.781--3.153 points and IDF1 by 2.494--5.837 points. To reduce the online overhead of this additional reasoning, Efficient HDA combines conflict-driven routing, historical computation reuse, and execution optimizations, including frontend quality statistics vectorization, enabling CHIR-MOT (efficient) to achieve 2.43 times the tracking-pipeline throughput of CHIR-MOT (standard) while maintaining nearly unchanged tracking accuracy.

\textbf{Our main contributions are as follows:}

(1) We revisit historical appearance in RGB-IR MOT from the perspective of identity continuation, identifying the need to coordinate historical discrimination, control over association changes, and identity retention beyond motion-track lifetimes.

(2) The proposed CHIR-MOT realizes controlled historical identity reasoning through selective historical association, cross-branch verification of association changes, and confirmed identity continuation after interruptions.

(3) Experiments across two benchmarks and two detection sources validate identity-association performance; Efficient HDA further improves online efficiency through conflict-driven routing, historical computation reuse, and execution optimizations.

\section{Related Work}
\label{sec:related_work}

\subsection{RGB-IR Multi-Object Tracking}
\label{subsec:2.1}

RGB-IR MOT exploits complementary visible and thermal observations to improve detection and identity association. The importance of this complementarity under diverse visual conditions is also reflected in LasHeR, an RGBT single-object tracking benchmark, and LLVIP, a paired dataset for low-light vision \cite{ref32,ref34}. Within MOT, PFTrack progressively integrates cross-modal and temporal information and introduces VT-MOT \cite{ref1}; UniRTL broadens evaluation to RGBT and low-light conditions and provides the unified UniS-MOT framework \cite{ref2}. ACNTrack combines agent cross-attention with a neural Kalman filter \cite{ref30}, while DM$^3$T uses diffusion-based alignment and refinement to harmonize modality features \cite{ref57}. Beyond fusion, RCA-MOT retains RGB-specific, infrared-specific, and fused identity representations and uses observation reliability to regulate association and appearance-memory updates \cite{ref3}. These approaches strengthen multimodal evidence and its use under changing observation conditions. CHIR-MOT investigates how that evidence, once accumulated over time, should support reliable identity continuation through controlled historical reasoning.

\subsection{Historical Appearance Modeling and Association}
\label{subsec:2.2}

Appearance-based association depends on both discriminative representations and their use over time. QDTrack improves instance correspondence through representation learning \cite{ref38}; BoT-SORT, Deep OC-SORT, GHOST, and BoostTrack further demonstrate the importance of combining and calibrating association cues \cite{ref36,ref37,ref39,ref40}. For historical appearance, DeepSORT retains a descriptor gallery, whereas StrongSORT aggregates observations with an exponential moving average \cite{ref4,ref5}. Online discriminative appearance learning and target-specific metric learning adapt comparisons to observed targets \cite{ref6,ref7,ref45}; recurrent multi-cue modeling and bilinear gating encode temporal context, while multi-track pooling uses competing targets to update appearance memory \cite{ref47,ref48,ref8}. HAT fits a training-free Fisher projection from historical trajectories to adapt ReID comparisons to the current sequence \cite{ref9}. Beyond individual appearance states, TransMOT models spatial--temporal interactions on a graph, and MOTIP formulates association as identity prediction from trajectory context \cite{ref52,ref43}. Together, these studies show how history can supply target references and improve scene-specific discrimination. CHIR-MOT focuses on controlling the resulting association changes: which existing correspondences historical discrimination may revise, and what evidence is required to accept those revisions.

\subsection{Long-Term Identity Continuity}
\label{subsec:2.3}

Long-term identity continuity is pursued through state propagation, temporal memory, and trajectory linking. Object-permanence tracking and Quo Vadis infer missing targets through recurrent memory and trajectory forecasting, respectively \cite{ref10,ref11}. TrackFormer, MOTR, and MOTRv2 propagate track queries \cite{ref12,ref13,ref51}; MeMOT and MeMOTR retain or aggregate historical embeddings to strengthen temporal representations \cite{ref14,ref15}. A complementary route connects observations or tracklets: neural graph solvers jointly infer correspondences, deep tracklet association learns tracklet similarities, and lifted disjoint paths and SUSHI organize trajectory links over longer temporal ranges \cite{ref49,ref58,ref59,ref60}. AFLink uses appearance-free spatiotemporal reasoning to connect established tracklets \cite{ref5}, while UniS-MOT also incorporates long-term ReID matching \cite{ref2}. These approaches differ in what they retain, when they establish links, and whether they propagate target states or reconnect trajectories. LIC addresses online continuation after motion-track retirement by retaining multimodal identity appearance and confirming historical ID inheritance before a new tracklet's first output, while preserving its newly initialized motion state.

\section{Method}
\label{sec:method}

\begin{figure}[!htbp]
\centering
\includegraphics[width=\linewidth,height=0.64\textheight,keepaspectratio]{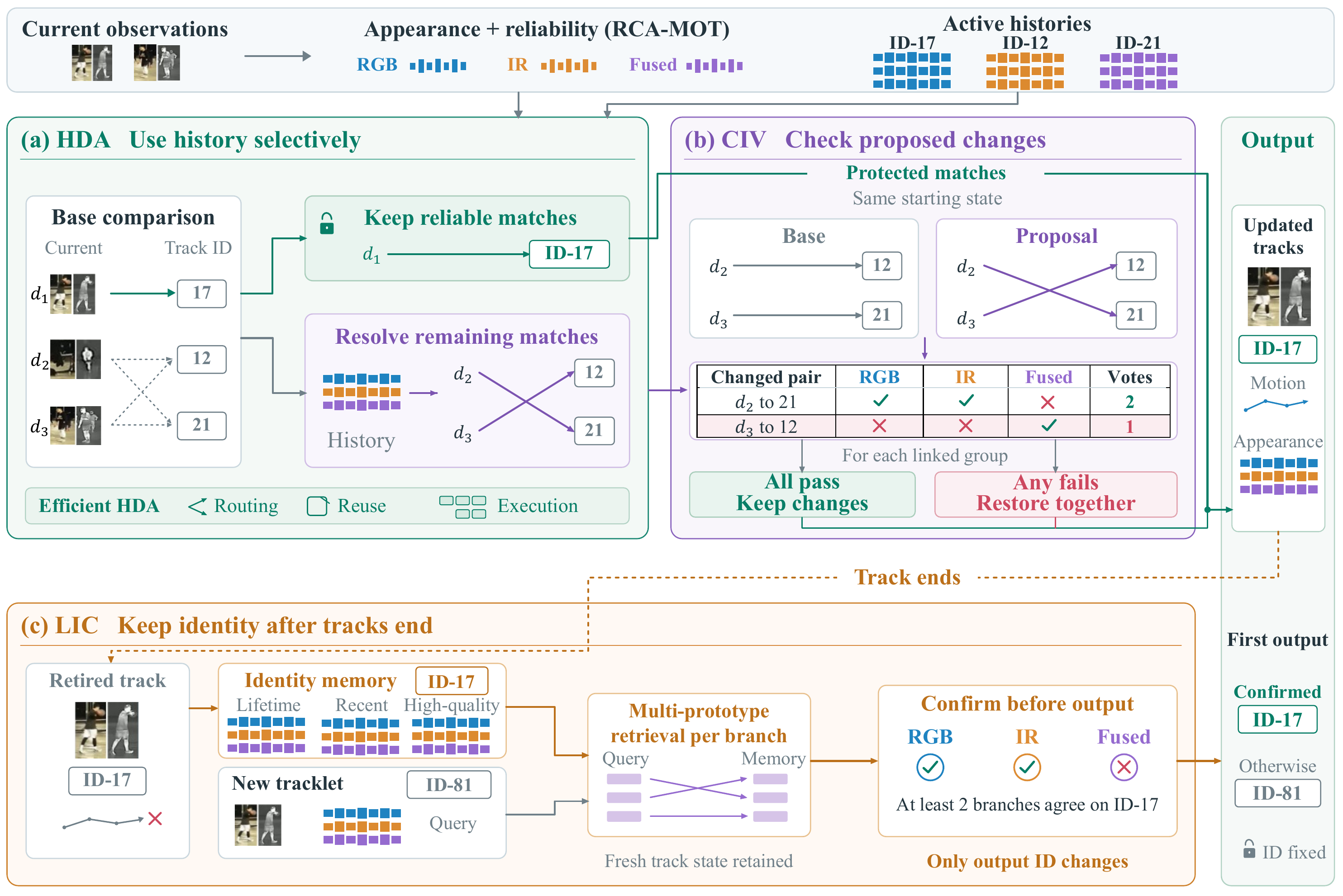}
\caption{Overview of CHIR-MOT. The top strip shows the three-branch appearance and reliability processing inherited from RCA-MOT, together with active trajectory histories. (a) HDA preserves reliable base matches and proposes historical associations for residual candidates; Efficient HDA optimizes routing, historical reuse, and execution. (b) CIV compares base and historical assignments from the same state, verifies changed correspondences, and jointly restores related matches when support is insufficient. (c) LIC retains lifetime-mean, recent, and high-quality prototypes of retired identities. Branch-wise multi-prototype retrieval and cross-branch confirmation determine ID inheritance before a new track's first output. Only the output ID is inherited; the new motion and short-term appearance states are retained, and the output ID is fixed after first output. Dashed orange arrows indicate track retirement across time.}
\label{fig:2}
\end{figure}

CHIR-MOT uses historical appearance evidence to establish and maintain identity links over time, as shown in Fig.~\ref{fig:2}. Specifically, (1) HDA uses trajectory histories to distinguish similar targets and proposes historical associations for residual candidates while protecting reliable base matches; (2) CIV verifies history-induced correspondence changes against a base assignment from the same pre-association state and jointly restores related matches when support is insufficient; and (3) LIC retains identity evidence from retired tracks and uses retrieval and confirmation to enable a newly initialized track to inherit a historical ID before first output, while preserving its newly initialized motion state. Together, these mechanisms support the discrimination, confirmation, and continuation of identity links, allowing historical evidence to serve persistent identity maintenance.

We adopt the RGB-specific, infrared-specific, and fused identity representations, reliability estimation, and base appearance processing of RCA-MOT \cite{ref3}. The proposed mechanisms operate at inference time without retraining the ReID network. At frame $t$, let $\mathcal D^t$ and $\mathcal T^{t-1}$ denote the current detections and tracks entering association, respectively. For branch $b\in\mathcal B=\{R,I,F\}$, where $R$, $I$, and $F$ denote the RGB, infrared, and fused branches, respectively, $\mathbf f^t_{j,b}$ denotes the appearance descriptor of detection $j$, and $\bar{\mathbf f}^{\,t-1}_{i,b}$ denotes the smoothed appearance reference of track $i$. Smoothed references support base association, retained trajectory observations construct scene-conditioned discriminative transformations, and appearance prototypes of retired identities are stored in a separate identity bank for subsequent inheritance. Cost matrices use detections as rows and tracks as columns; time indices are omitted where unambiguous. Supplementary Section S1 summarizes the evidence states and complete online procedure.

\subsection{History-Discriminative Association}
\label{subsec:3.1}

\begin{figure}[!htbp]
\centering
\includegraphics[width=\linewidth,height=0.64\textheight,keepaspectratio]{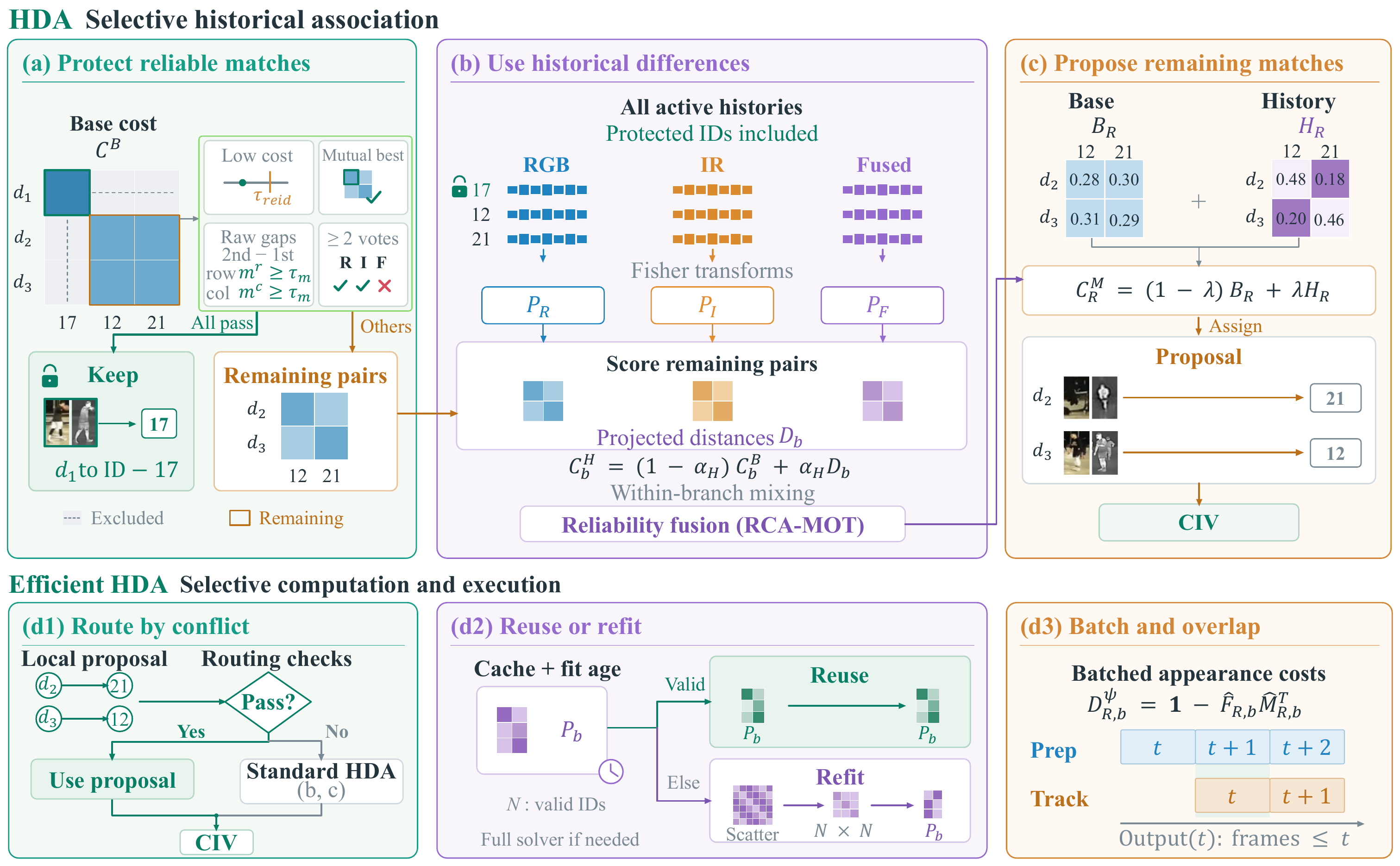}
\caption{HDA and its efficient implementation. (a) Low base cost, mutual optimality, raw row/column gaps without normalization, and branch support select protected matches; their rows and columns are removed from reassignment. (b) All active histories, including those of protected tracks, fit branch-wise transformations. Original and projected distances are mixed within each branch before RCA-MOT's reliability processing. (c) Residual base and historical costs are mixed to generate the proposal. (d1) A lightweight proposal is used only when all routing checks pass; otherwise, standard HDA is executed. Both paths undergo CIV. (d2) Cache validity determines reuse or refitting; compact refitting falls back to the full solver when necessary. (d3) Batched appearance distances and overlapping frontend preparation with tracking reduce execution overhead while preserving online causality. IDs and costs are illustrative.}
\label{fig:3}
\end{figure}

RCA-MOT regulates multimodal appearance through reliability, but its base association still compares current detections with track references in the existing appearance space. When targets look similar, distances in this space may not resolve their correspondences, whereas accumulated trajectory observations can reveal additional identity differences specific to the current scene. History-Discriminative Association (HDA) strengthens this discrimination while restricting the scope of historical intervention: it first protects sufficiently supported base matches, then uses historical discriminative costs to propose associations among residual candidates. Fig.~\ref{fig:3} summarizes the procedure.

\lead{Base association and evidence sources.}
We retain RCA-MOT's RGB, infrared, and fused descriptors, together with track appearance references updated under its reliability control. For detection $j$ and track $i$, the base appearance cost in the RGB, infrared, or fused branch $b$ is

\begin{equation}
C^{B}_{ji,b}
=
1-\cos\left(
\mathbf f^{t}_{j,b},
\bar{\mathbf f}^{\,t-1}_{i,b}
\right),
\qquad b\in\{R,I,F\}.
\end{equation}

The branch-wise reliability of the current observation, $\mathbf q_j^t=(q_{j,R}^t,q_{j,I}^t,q_{j,F}^t)$, is produced by RCA-MOT's training-free target--local-scene estimator. It regulates branch contributions and calibrates candidates near the acceptance boundary. We denote this inherited processing by $\Phi_{\mathrm{RCA}}$, yielding the base association cost

\begin{equation}
\mathbf C^{B}
=
\Phi_{\mathrm{RCA}}
\left(
\{\mathbf C^{B}_{b}\}_{b\in\{R,I,F\}};
\mathbf q^{t}
\right).
\end{equation}

Here, $\mathbf q^t$ collects reliability estimates for the current detections, and $\Phi_{\mathrm{RCA}}$ is shorthand for the inherited processing. The Hungarian algorithm \cite{ref16} then produces a one-to-one assignment, filtered by the ReID threshold $\tau_{\mathrm{reid}}$:

\begin{equation}
\Pi_B
=
\operatorname{Assign}\left(\mathbf C^{B}\right).
\end{equation}

We use $\operatorname{Assign}$ to denote this assignment-and-filtering procedure throughout. Base association already uses historical observations through track appearance references; HDA additionally adapts the identity-comparison space using trajectory histories.

\lead{Protecting reliable base matches.}
A low matching cost does not necessarily establish an unambiguous correspondence: other candidates may have similar costs, and different appearance branches may favor different identities. HDA therefore jointly checks mutual optimality, candidate separation, and cross-branch support to identify base matches that do not require historical revision (Fig.~\ref{fig:3}(a)).

For the base cost matrix, we compute the raw gaps between the two smallest costs in each row and column:

\begin{equation}
m^{r}_{j}
=
C^{B}_{j,(2)}-C^{B}_{j,(1)},
\qquad
m^{c}_{i}
=
C^{B}_{(2),i}-C^{B}_{(1),i}.
\end{equation}

The row margin measures the separation between the best and second-best tracks for detection $j$; the column margin measures the separation between the best and second-best detections for track $i$. Neither margin undergoes additional normalization.

A base match $(j,i)\in\Pi_B$ must first be optimal in both its row and column:

\begin{equation}
i=\arg\min_k C^{B}_{jk},
\qquad
j=\arg\min_{\ell}C^{B}_{\ell i}.
\end{equation}

It must also satisfy

\begin{equation}
C^{B}_{ji}<\tau_{\mathrm{reid}},
\qquad
m^{r}_{j}\geq\tau_m,
\qquad
m^{c}_{i}\geq\tau_m,
\end{equation}

\begin{equation}
\sum_{b\in\{R,I,F\}}
\mathbb I
\left[
i=\arg\min_k C^{B}_{jk,b}
\right]
\geq 2.
\end{equation}

The last condition requires at least two base appearance branches to support the same track, where $\mathbb I$ is the indicator function. Matches satisfying these conditions form the protected set $\mathcal L$. Their detection rows and track columns are jointly removed from subsequent reassignment, leaving residual detection and track sets $\mathcal J_R$ and $\mathcal I_R$. These residual sets contain both unmatched objects and base matches that have not met the protection conditions. Historical evidence is thus permitted to revise only correspondences that still lack sufficient support.

\lead{Constructing three-branch historical discriminative evidence.}
HDA uses trajectory histories to construct a comparison space adapted to the current identities (Fig.~\ref{fig:3}(b)). Each track maintains a bounded queue of historical observations. Tracks serve as online identity classes, with recent observations receiving greater statistical weight. Tracks participating in fitting jointly provide identity context for the current scene, including protected tracks: protection restricts changes to their correspondences while retaining their contribution to the discriminative space. The historical projection uses a trajectory-conditioned Fisher discriminant structure \cite{ref9} to emphasize differences between tracks and suppress within-track appearance variation in each branch. After feature selection and standardization, we construct between-class scatter and regularized within-class scatter; regularization mitigates unstable estimation from limited observations. The projection follows from the generalized eigenvalue problem

\begin{equation}
\mathbf S^{\mathrm{between}}_{b}\mathbf v
=
\gamma\,
\widetilde{\mathbf S}^{\mathrm{within}}_{b}\mathbf v.
\end{equation}

Directions associated with larger eigenvalues form the projection matrix $\mathbf P_b$, giving the historical transformation

\begin{equation}
\psi_b(\mathbf x)
=
\mathbf P_b^\top\operatorname{Std}_b(\mathbf x).
\end{equation}

Here, $\operatorname{Std}_b$ includes feature selection and standardization determined from historical observations. Current detections and track references are compared after the same transformation:

\begin{equation}
C^{H}_{ji,b}
=
(1-\alpha_H)C^{B}_{ji,b}
+
\alpha_H
\left[
1-\cos\left(
\psi_b(\mathbf f_{j,b}),
\psi_b(\bar{\mathbf f}_{i,b})
\right)
\right].
\end{equation}

The matrix $\mathbf D_b$ in Fig.~\ref{fig:3}(b) contains these projected cosine distances for branch $b$. Because the projection is fitted from finite observations, $\alpha_H$ blends projected and original distances, allowing scene-specific discrimination and general appearance information to contribute jointly. A branch falls back to its base cost when history is insufficient or estimation is unstable.

The three historical branch costs then undergo the same reliability processing as base association:

\begin{equation}
\mathbf C^{H}
=
\Phi_{\mathrm{RCA}}
\left(
\{\mathbf C^{H}_{b}\}_{b\in\{R,I,F\}};
\mathbf q^{t}
\right).
\end{equation}

This reuses reliability estimates from the same current observations while replacing the input with historical discriminative costs. Additional discrimination from history therefore remains constrained by current observation quality. The history queues used for transformation fitting and RCA-MOT's smoothed track references have distinct roles: the former adapt the comparison space, while the latter provide the appearance references being compared.

\lead{Reassigning residual candidates.}
As shown in Fig.~\ref{fig:3}(c), we extract base and historical costs between residual detections and tracks:

\begin{equation}
\mathbf B_R
=
\mathbf C^{B}[\mathcal J_R,\mathcal I_R],
\qquad
\mathbf H_R
=
\mathbf C^{H}[\mathcal J_R,\mathcal I_R].
\end{equation}

Their mixture produces the historical association proposal:

\begin{equation}
\mathbf C^{M}_{R}
=
(1-\lambda)\mathbf B_R
+
\lambda\mathbf H_R,
\end{equation}

\begin{equation}
\Pi_M
=
\operatorname{Assign}\left(\mathbf C^{M}_{R}\right).
\end{equation}

After branch reliability weighting and boundary calibration, $\lambda$ regulates the influence of aggregated historical costs on residual assignment. The protected set remains fixed throughout reassignment, and the proposal changes only residual correspondences, directing additional discrimination toward unresolved identity links.

\lead{Efficient HDA: organizing historical computation around association needs.}
HDA restricts which correspondences historical evidence may revise; Efficient HDA aligns computation with those association needs. Specifically, it selects a proposal-generation path according to residual conflicts, checks whether the historical model requires updating, and batches the necessary appearance comparisons and frontend processing. This reduces repeated modeling, fragmented calls, and execution waits in historical reasoning (Fig.~\ref{fig:3}(d1--d3)).

\lead{Conflict-driven routing.}
As shown in Fig.~\ref{fig:3}(d1), after base-match protection, the router examines a lightweight historical proposal for local residual competition. It considers the conflict structure, separation of base candidates, cross-branch support, historical cost improvement, and usable history. These checks select the proposal-generation path; acceptance of the resulting identity changes remains subject to CIV. The routing decision is written as

\begin{equation}
r_t
=
g_{\mathrm{local}}^t
g_{\mathrm{amb}}^t
g_{\mathrm{vote}}^t
g_{\mathrm{gain}}^t
g_{\mathrm{hist}}^t,
\qquad
\Pi_M^t=
\begin{cases}
\Pi_{\mathrm{fast}}^t,&r_t=1,\\
\Pi_{\mathrm{standard}}^t,&r_t=0.
\end{cases}
\end{equation}

Each factor is a binary routing test: $g_{\mathrm{local}}^t$ concerns local residual conflicts; $g_{\mathrm{amb}}^t$ identifies closely competing base candidates; $g_{\mathrm{vote}}^t$ requires at least two appearance branches to support the historical alternative; $g_{\mathrm{gain}}^t$ checks its improvement under reliability-weighted historical costs; and $g_{\mathrm{hist}}^t$ checks the availability and recency of supporting observations. All five tests must pass to use the lightweight proposal; otherwise, standard HDA is executed. Both paths preserve protected matches and pass their proposals to CIV before state updates.

\lead{Historical reuse and compact solution.}
For the selected path, the cache is checked using track identifiers, valid history counts, and the prescribed refitting rules before histories are materialized, statistics reconstructed, or projections fitted (Fig.~\ref{fig:3}(d2)). When refitting is required, we exploit the low-rank constraint on between-class scatter:

\begin{equation}
\operatorname{rank}
\left(\mathbf S_b^{\mathrm{between}}\right)
\leq N_{\mathrm{cls}}-1,
\end{equation}

Here, $N_{\mathrm{cls}}$ is the number of valid identity classes, denoted by $N$ in Fig.~\ref{fig:3}(d2). Let the between-class scatter be $\mathbf U_b\mathbf U_b^\top$ and the Cholesky factorization of regularized within-class scatter be $\mathbf L_b\mathbf L_b^\top$. The projection can then be recovered through an eigendecomposition whose dimension is determined by the number of classes:

\begin{equation}
\mathbf B_b=\mathbf L_b^{-1}\mathbf U_b,
\qquad
\mathbf B_b^\top\mathbf B_b
=
\mathbf Q_b\boldsymbol\Lambda_b\mathbf Q_b^\top,
\end{equation}

\begin{equation}
\mathbf P_b
=
\mathbf L_b^{-\top}
\mathbf B_b\mathbf Q_b
\boldsymbol\Lambda_b^{-1/2}.
\end{equation}

Only valid positive eigenvalues are used to recover the projection; failed numerical checks trigger the full solver. Caching avoids unnecessary reconstruction, while the compact solution reduces the cost of necessary reconstruction.

\lead{Batched computation and causal execution.}
As shown in Fig.~\ref{fig:3}(d3), once the historical model is determined, residual detections and track references undergo the same historical transformation. Their row-normalized features form matrices $\widehat{\mathbf F}_{R,b}$ and $\widehat{\mathbf M}_{R,b}$, yielding all projected distances in the branch at once:

\begin{equation}
\mathbf D^{\psi}_{R,b}
=
\mathbf 1
-
\widehat{\mathbf F}_{R,b}
\widehat{\mathbf M}_{R,b}^{\top}.
\end{equation}

Here, $\mathbf 1$ is an all-ones matrix of the corresponding size. The resulting distances enter the branch mixture and reliability processing defined above. Historical distances are constructed only for residual candidates; compatible base appearance comparisons and LIC prototype retrieval also use grouped matrix operations. The frontend batches RGB/IR crop encoding and consolidates device transfers. To reduce regional-statistics overhead in reliability estimation, we use quality statistics vectorization (QVec): integral images of grayscale intensities and their squares enable batched computation of target-region and local-background means and standard deviations, which are then supplied to RCA-MOT's original reliability formulas. Finally, preparation for the next frame that is independent of the current tracking state overlaps the current frame's track update, while each current output depends only on observations available up to that frame. These optimizations concentrate necessary computation and preserve the causal order of online identity reasoning. Before being written into track states, the resulting association proposal still undergoes the cross-branch verification described next. Supplementary Section S2 provides additional computational and implementation details.

\subsection{Cross-Branch Intervention Verification}
\label{subsec:3.2}

\begin{figure}[!htbp]
\centering
\includegraphics[width=\linewidth,height=0.64\textheight,keepaspectratio]{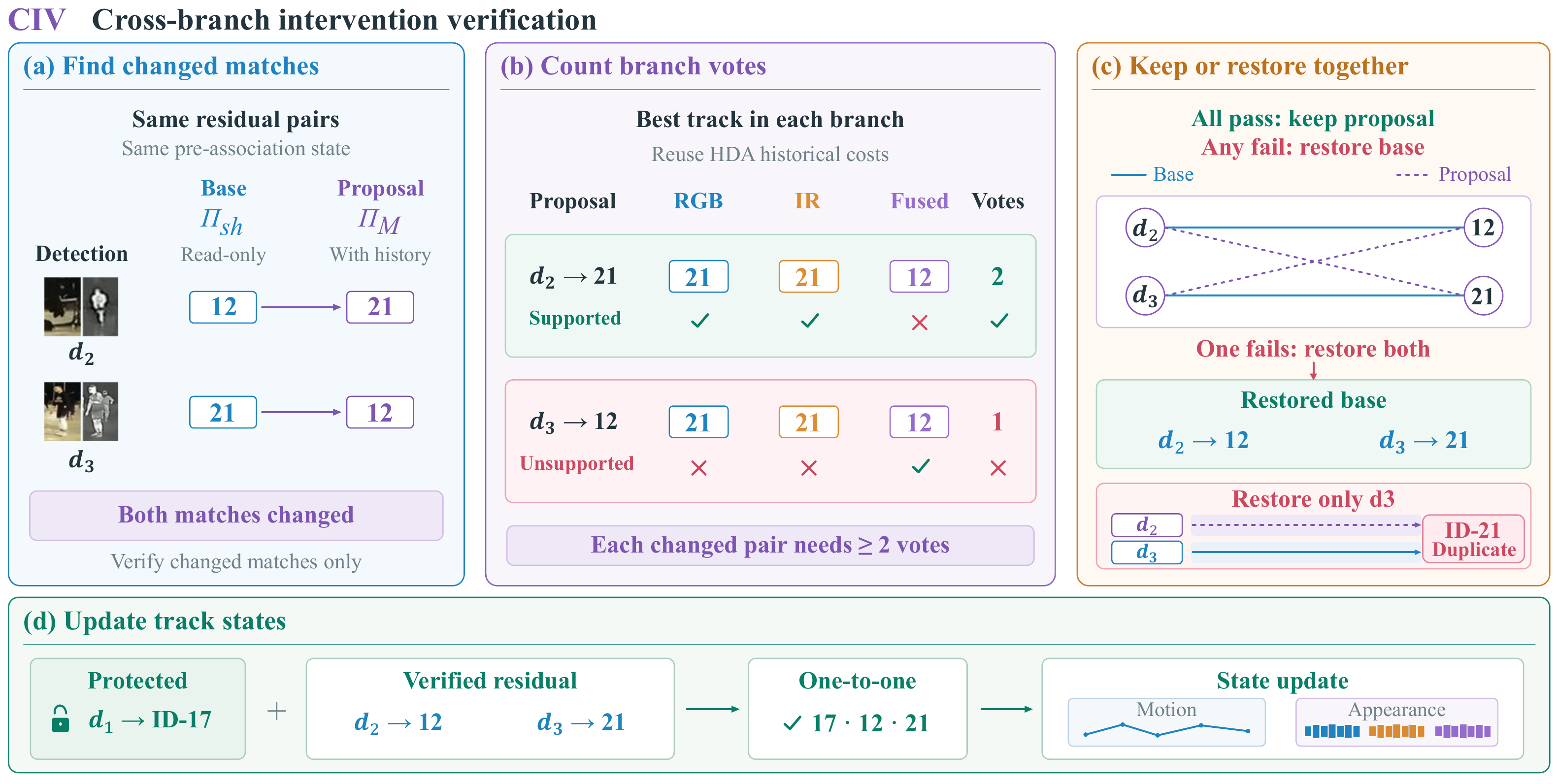}
\caption{Cross-branch intervention verification. (a) Identify changes between the historical proposal and a read-only base assignment using the same residual candidates and pre-association state. (b) Reuse historical branch costs and count equal branch votes: a branch supports a proposed track when it ranks that track first within the residual candidate set; at least two votes are required by default. (c) Retain the proposal only if all changed correspondences in a connected matching component pass verification; otherwise restore that component's complete base assignment. The single-edge rollback example illustrates how independent restoration can produce duplicate assignments. (d) Merge verified residual and protected matches before updating track states, preserving one-to-one association.}
\label{fig:4}
\end{figure}

HDA protects reliable base matches and uses historical discriminative evidence to propose associations for residual candidates. However, a reduction in mixed cost may be driven primarily by one branch, without support for the same identity from the others. Cross-Branch Intervention Verification (CIV) therefore verifies history-induced changes before state updates: it establishes a base reference from the same state, checks cross-branch support for new correspondences, and jointly restores unsupported associations. As illustrated in Fig.~\ref{fig:4}, identity links proposed by historical evidence enter persistent track states only after verification.

\lead{Identifying history-induced association changes.}
Using the same pre-association state and residual candidates as the historical proposal, CIV solves a read-only shadow assignment with base costs and identifies detections whose outcomes change (Fig.~\ref{fig:4}(a)):

\begin{equation}
\Pi_{\mathrm{sh}}
=
\operatorname{Assign}(\mathbf B_R),
\qquad
\mathcal U
=
\left\{
j\in\mathcal J_R:
a_M(j)\neq a_{\mathrm{sh}}(j)
\right\}.
\end{equation}

Here, $a_M(j)$ and $a_{\mathrm{sh}}(j)$ return the tracks assigned to detection $j$ by the historical proposal and shadow assignment, respectively; $\varnothing$ denotes an unmatched detection. Holding the state and candidate sets fixed isolates changes induced by historical evidence from changes in candidate scope caused by protection. The change set includes both identity substitutions and transitions between matched and unmatched states. Unchanged detections require no additional verification, and the shadow assignment does not update track states.

\lead{Verifying historical changes across branches.}
For a detection $j\in\mathcal U$ proposed to match track $i=a_M(j)\neq\varnothing$, CIV reuses HDA's historical branch costs and counts the branches supporting that identity within the same residual candidate set (Fig.~\ref{fig:4}(b)):

\begin{equation}
v^{H}_{ji}
=
\sum_{b\in\{R,I,F\}}
\mathbb I
\left[
i=
\arg\min_{k\in\mathcal I_R}
C^{H}_{jk,b}
\right].
\end{equation}

By default, at least two branches must rank the proposed track as their best candidate, checking whether the aggregate preference reflected by the mixed cost has cross-branch support. A proposal that changes a detection to unmatched has no target identity to support, so its support count is zero. Whereas HDA uses base branch costs to protect existing matches, CIV uses historical branch costs to verify new changes. It thus adds an acceptance condition using existing evidence, without an additional appearance-distance threshold or a learned verifier.

\lead{Joint rollback under one-to-one constraints.}
Changes are coupled through shared candidates. In Fig.~\ref{fig:4}(c), the historical proposal reassigns $d_2$ and $d_3$ to ID-21 and ID-12, respectively. If the change for $d_3$ fails verification, restoring only $d_3$ to ID-21 would duplicate the assignment retained by $d_2$. Related changes must therefore be retained or restored jointly within the same matching component. CIV therefore takes the union of matching edges from the historical and shadow assignments and partitions the resulting detection--track graph into connected components. Differences between the two matchings form alternating paths or cycles. Within each component, CIV either retains the proposal or restores the reference jointly (Fig.~\ref{fig:4}(c)):

\begin{equation}
\Pi_V(\mathcal C)
=
\begin{cases}
\Pi_{\mathrm{sh}}(\mathcal C),
& \text{if }\mathcal C\text{ contains a change that fails verification},\\
\Pi_M(\mathcal C),
& \text{otherwise},
\end{cases}
\end{equation}

\begin{equation}
\Pi
=
\mathcal L
\cup
\bigcup_{\mathcal C}\Pi_V(\mathcal C).
\end{equation}

Here, $\Pi(\mathcal C)$ denotes the matching edges of the corresponding assignment within component $\mathcal C$. Components share no endpoints, so joint rollback preserves one-to-one matching and confines restoration to the affected component; other components can retain their historical proposals. The verified result is merged with protected matches before track states are updated (Fig.~\ref{fig:4}(d)). Historical association changes therefore enter persistent track states only with sufficient cross-branch support and under one-to-one matching constraints.

\subsection{Long-Term Identity Continuation}
\label{subsec:3.3}

\begin{figure}[!htbp]
\centering
\includegraphics[width=\linewidth,height=0.64\textheight,keepaspectratio]{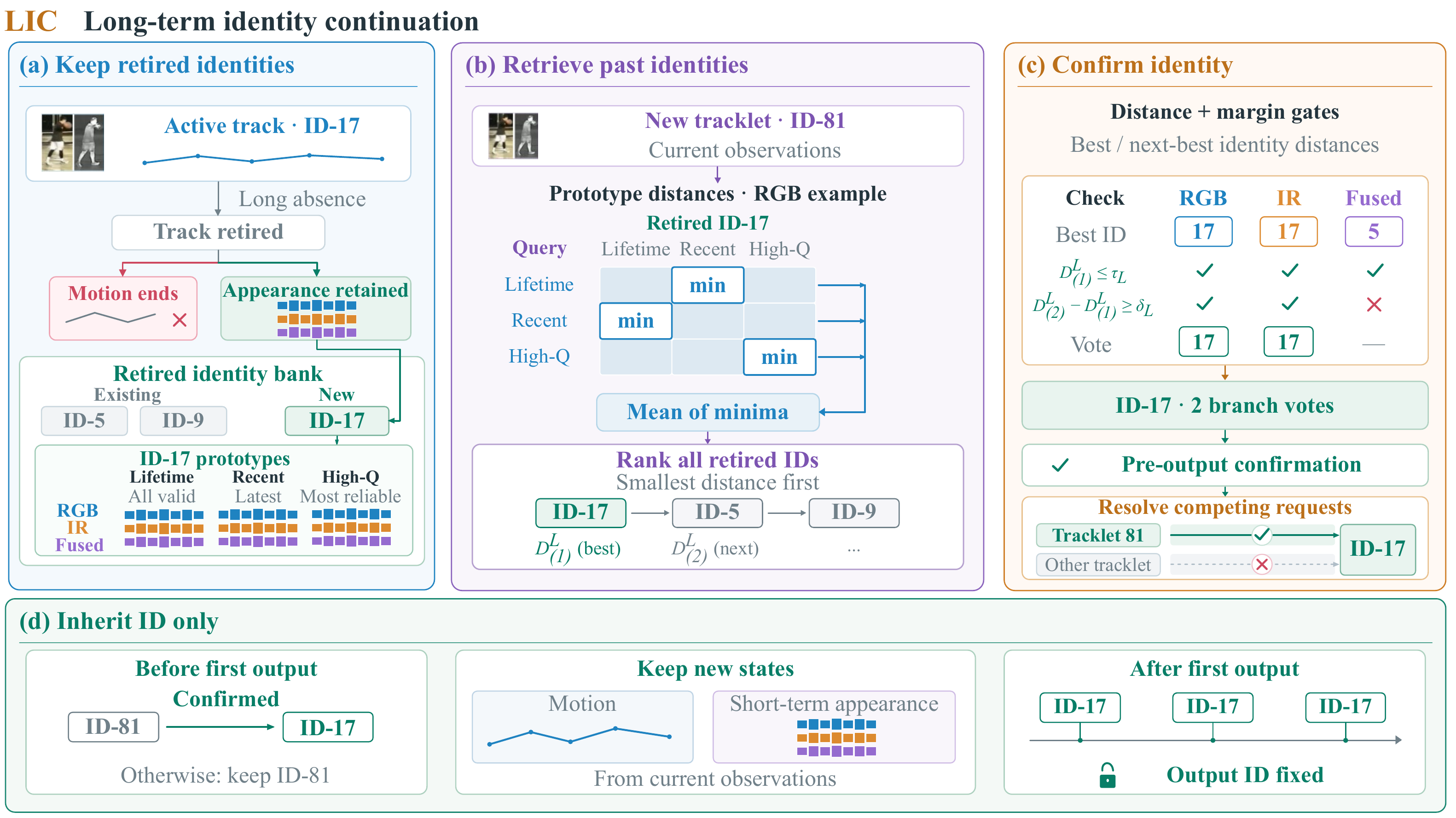}
\caption{Long-term identity continuation. (a) After a prolonged absence retires a track, its active motion tracking ends and eligible identity appearance is added to the retired identity bank. Each identity retains lifetime-mean, recent, and high-quality prototypes in the RGB, infrared, and fused branches. (b) The RGB example matches each query prototype to its nearest prototype of a given historical identity and averages the minimum distances; the resulting identity distances rank all retired candidates. (c) Distance and competitive-margin gates filter branch nominations. RGB and infrared support ID-17, whereas the fused branch abstains because its margin is insufficient. Cross-branch support, pre-output confirmation, and request conflict resolution determine inheritance. (d) Before first output, a confirmed new track changes ID-81 to ID-17; otherwise, it retains ID-81. Only the output ID is inherited. Motion and short-term appearance remain initialized from current observations, and the output ID is fixed after first output.}
\label{fig:5}
\end{figure}

The lifetime of a motion track does not always coincide with the period over which its identity evidence remains informative. After a prolonged unmatched period, a track retires and its motion state may no longer be suitable for predicting the target's position, although its accumulated appearance may still identify the returning target. If that appearance is also excluded from association, informative identity evidence can no longer support subsequent continuation. Long-Term Identity Continuation (LIC) therefore stores identity appearance in a bank independent of active motion tracks. When a target reappears and a new track is initialized, retrieval and confirmation determine historical ID inheritance while preserving motion and short-term appearance states initialized from current observations. Fig.~\ref{fig:5} illustrates this process.

\lead{Retaining multi-branch evidence from retired identities.}
When a track has remained unmatched for more than $T_{\mathrm{lost}}$ frames and meets the retention criteria, LIC stores its identity, last observed time, and appearance prototypes in a separate identity bank (Fig.~\ref{fig:5}(a)). Descriptors and branch reliability are inherited from RCA-MOT. Each identity maintains three prototypes in branch $b$:

\begin{equation}
\mathcal P_{i,b}
=
\left\{
\mathbf p^{\mathrm{hist}}_{i,b},
\mathbf p^{\mathrm{recent}}_{i,b},
\mathbf p^{\mathrm{highq}}_{i,b}
\right\}.
\end{equation}

The lifetime-mean prototype summarizes overall appearance by averaging valid descriptors over the track's lifetime and normalizing the result. The recent prototype uses the last $K_r$ valid observations to retain appearance near disappearance. The high-quality prototype selects the $K_q$ observations with the highest branch reliability and normalizes their reliability-weighted mean. Together, these prototypes cover different temporal ranges and observation qualities. A new tracklet $U_j$ constructs its query set $\mathcal Q_{j,b}$ using the same rules and only observations available so far. In this section, $j$ indexes new tracklets and $i$ indexes retired identities. Long-term retrieval prototypes are maintained separately from the smoothed references used in base association.

\lead{Retrieving historical identities with clear support.}
A returning target may differ in pose and observation quality from its appearance before disappearance. Each query prototype therefore first finds its most compatible historical prototype, after which support is aggregated across queries (Fig.~\ref{fig:5}(b)):

\begin{equation}
D^{L}_{ji,b}
=
\frac{1}{|\mathcal Q_{j,b}|}
\sum_{\mathbf u\in\mathcal Q_{j,b}}
\min_{\mathbf p\in\mathcal P_{i,b}}
\left[1-\cos(\mathbf u,\mathbf p)\right].
\end{equation}

The matrix in Fig.~\ref{fig:5}(b) illustrates the RGB comparison with one retired identity; the same operation is performed for the other retired identities. Averaging the per-query minimum distances integrates support from multiple query prototypes and reduces the dominance of a single accidentally similar prototype pair. Branch $b$ first nominates the nearest historical identity:

\begin{equation}
i^{*}_{j,b}
=
\arg\min_i D^{L}_{ji,b}.
\end{equation}

Let $D^{L}_{j(1),b}$ and $D^{L}_{j(2),b}$ denote the smallest and second-smallest identity distances across distinct retired identities, rather than distances between individual prototypes. A nomination receives branch support only if

\begin{equation}
D^{L}_{j(1),b}\leq\tau_L,
\qquad
D^{L}_{j(2),b}-D^{L}_{j(1),b}\geq\delta_L.
\end{equation}

The distance threshold checks appearance compatibility, while the competitive margin checks separation from other historical candidates (Fig.~\ref{fig:5}(c)). These conditions convert multi-prototype comparisons into branch nominations with explicit support.

\lead{Cross-branch support and pre-output confirmation.}
Modality degradation can make an individual branch favor an incorrect identity. LIC therefore requires at least two branches to support the same historical identity under the retrieval gates above. The reported configurations use one valid pre-output confirmation to admit an identity request (Fig.~\ref{fig:5}(c)). If multiple new tracklets request the same historical identity, their mean distance and competitive margin over supporting branches determine the strongest request; only that request is retained to prevent duplicate assignment.

\lead{Identity inheritance before first output.}
A new tracklet's first normal output is the deadline for identity confirmation (Fig.~\ref{fig:5}(d)). Successful confirmation transfers only the historical output ID, retaining the motion and short-term appearance states initialized from current observations. Otherwise, the tracklet uses its newly allocated ID. Its output identity remains fixed after first output. Historical identity evidence can thus connect two successive motion tracks, while current motion and short-term appearance continue to be established from new observations, extending identity continuation beyond retirement of the old track. Supplementary Section S5 provides retrieval, conflict-resolution, and executed-event audit details.

\section{Experiments}
\label{sec:experiments}

\subsection{Experimental Setup}
\label{subsec:4.1}

\lead{Datasets and metrics.}
We evaluate on VT-MOT Protocol I \cite{ref1} and the RGB--IR split of UniRTL \cite{ref2,ref3}. VT-MOT contains 462 training and 120 test sequences. For UniRTL, we use the same split as RCA-MOT, comprising 30 training and 20 test sequences. TrackEval \cite{ref56} computes HOTA, DetA, AssA \cite{ref17}, MOTA, MOTP \cite{ref18}, and IDF1 \cite{ref19}. HOTA jointly measures detection and association, while AssA and IDF1 reflect association quality and identity consistency, respectively; our analysis therefore focuses on these three metrics.

\lead{Comparison conditions.}
Two detection sources, PFTrack and YOLO-RGBT, yield four evaluation settings across the two datasets. In each setting, CHIR-MOT uses the same detection boxes, detection scores, and ReID weights as RCA-MOT to evaluate the gains from the proposed historical identity reasoning. RCA-MOT always refers to its original complete implementation. The additional CHIR-MOT mechanisms operate at inference time without ReID retraining, and historical observations and identity prototypes are constructed only from information available up to the current time. Core ablations and historical association analyses use VT-MOT with PFTrack detections and fixed cached appearance descriptors and reliability inputs. The standard implementation with HDA, CIV, and LIC enabled is denoted CHIR-MOT (standard); the implementation using the complete Efficient HDA acceleration is denoted CHIR-MOT (efficient). Unless explicitly labeled in the efficiency analysis, CHIR-MOT accuracy results refer to the standard implementation.

\lead{Online efficiency protocol.}
Online efficiency is evaluated on all 120 VT-MOT test sequences, totaling 83,027 frames, using one V100 GPU. Timing includes image reading and decoding, online ReID and reliability computation, association, and track updates; detector inference, warm-up, result writing, and metric evaluation are excluded. For each configuration, tracking-pipeline FPS is reported as the arithmetic mean over three complete timing runs. Accuracy is evaluated independently from the corresponding online outputs. Controlled accuracy analyses use fixed cached inputs, whereas online efficiency evaluation computes appearance inputs online; each table reports actual outputs under its respective protocol. Supplementary Sections S1 and S6 provide computational settings, timing scope, and measurements.

\subsection{Overall Performance}
\label{subsec:4.2}

CHIR-MOT improves identity tracking on VT-MOT under both detection sources, as shown in Table~\ref{tab:1}. With PFTrack detections, it gains 1.926 HOTA and 2.494 IDF1 points over RCA-MOT. With YOLO-RGBT detections, the gains are 1.781 and 2.664 points, respectively, yielding the highest HOTA and IDF1 in the table. These results show that controlling historical discrimination and identity continuation provides additional gains even with a strong association foundation from reliability-aware appearance modeling.

\begin{table}[!htbp]
\centering
\caption{Performance on VT-MOT Protocol I. Parentheses indicate the detection source; bold denotes the best result in each column.}
\label{tab:1}
\begingroup
\singlespacing
\normalsize
\setlength{\tabcolsep}{2.5pt}
\renewcommand{\arraystretch}{1.08}
\begin{tabular}{@{}lrrrrr@{}}
\toprule
Method & HOTA $\uparrow$ & DetA $\uparrow$ & MOTA $\uparrow$ & MOTP $\uparrow$ & IDF1 $\uparrow$ \\
\midrule
FairMOT \cite{ref21} & 37.350 & 34.628 & 37.266 & 72.525 & 45.795 \\
CenterTrack \cite{ref22} & 39.045 & 38.104 & 30.585 & 72.874 & 44.420 \\
TraDeS \cite{ref23} & 38.319 & 36.370 & 34.632 & 72.295 & 47.008 \\
TransTrack \cite{ref24} & 38.000 & 35.711 & 36.156 & 73.823 & 43.567 \\
ByteTrack \cite{ref25} & 38.393 & 32.122 & 33.151 & 73.483 & 45.757 \\
OC-SORT \cite{ref26} & 31.479 & 25.244 & 28.948 & 73.150 & 38.086 \\
MixSort-OC \cite{ref27} & 39.090 & 33.109 & 31.330 & 73.632 & 45.799 \\
MixSort-Byte \cite{ref27} & 39.575 & 34.806 & 31.593 & 73.049 & 46.367 \\
PID-MOT \cite{ref28} & 35.621 & 33.245 & 33.333 & 71.794 & 42.430 \\
Hybrid-SORT \cite{ref29} & 39.485 & 34.619 & 31.074 & 72.840 & 46.310 \\
PFTrack \cite{ref1} & 41.068 & 41.631 & 43.088 & 73.949 & 47.254 \\
UniS-MOT \cite{ref2} & 41.730 & 41.270 & 32.650 & 72.740 & 47.310 \\
RCA-MOT \cite{ref3} (PFTrack) & 45.042 & 39.143 & 41.791 & 74.069 & 57.108 \\
CHIR-MOT (PFTrack) & 46.968 & 40.828 & 43.163 & 74.121 & 59.602 \\
RCA-MOT \cite{ref3} (YOLO-RGBT) & 47.132 & 40.921 & 47.029 & 76.537 & 58.859 \\
CHIR-MOT (YOLO-RGBT) & \textbf{48.913} & \textbf{42.443} & \textbf{48.717} & \textbf{76.597} & \textbf{61.523} \\
\bottomrule
\end{tabular}
\endgroup
\end{table}

The gains also extend to UniRTL (Table~\ref{tab:2}). With PFTrack detections, CHIR-MOT achieves 58.290 HOTA and 75.442 IDF1, improving over RCA-MOT by 3.153 and 5.837 points, respectively. With YOLO-RGBT detections, the gains are 1.909 HOTA and 3.318 IDF1 points. Although DetA and MOTA decrease slightly, HOTA and IDF1 improve under both detection sources, indicating better overall tracking and identity preservation. Across all four settings, HOTA gains range from 1.781 to 3.153 points, and IDF1 gains range from 2.494 to 5.837 points.

\begin{table}[!htbp]
\centering
\caption{Performance on the UniRTL RGB--IR test split. \textsuperscript{\dag} denotes reproduction on the UniRTL RGB--IR split used in this study; bold denotes the best result in each column.}
\label{tab:2}
\begingroup
\singlespacing
\normalsize
\setlength{\tabcolsep}{2.5pt}
\renewcommand{\arraystretch}{1.08}
\begin{tabular}{@{}lrrrrr@{}}
\toprule
Method & HOTA $\uparrow$ & DetA $\uparrow$ & MOTA $\uparrow$ & MOTP $\uparrow$ & IDF1 $\uparrow$ \\
\midrule
PFTrack \cite{ref1}\textsuperscript{\dag} & 46.568 & \textbf{55.043} & 66.946 & 77.732 & 52.911 \\
UniS-MOT \cite{ref2}\textsuperscript{\dag} & 49.062 & 50.678 & 50.577 & 78.905 & 56.816 \\
RCA-MOT \cite{ref3} (PFTrack) & 55.137 & \textbf{55.043} & \textbf{68.028} & 78.140 & 69.605 \\
CHIR-MOT (PFTrack) & \textbf{58.290} & 54.995 & 67.880 & 78.163 & \textbf{75.442} \\
RCA-MOT \cite{ref3} (YOLO-RGBT) & 49.384 & 48.484 & 54.382 & 79.033 & 61.225 \\
CHIR-MOT (YOLO-RGBT) & 51.293 & 48.216 & 53.915 & \textbf{79.041} & 64.543 \\
\bottomrule
\end{tabular}
\endgroup
\end{table}

\subsection{Contributions of the Core Mechanisms}
\label{subsec:4.3}

Table~\ref{tab:3} examines the contributions of HDA, CIV, and LIC to identity continuation with fixed detection and appearance inputs. Enabling HDA alone improves HOTA and IDF1 over RCA-MOT by 1.397 and 1.184 points, respectively. Enhancing discrimination through trajectory histories while protecting reliable base matches therefore improves correspondences between current observations and existing identities.

Adding CIV to HDA further improves HOTA, AssA, and IDF1 by 0.266, 0.700, and 0.746 points, respectively. Although HDA already restricts the candidate scope of historical changes, these results show that residual changes still benefit from verification before state updates. Cross-branch support and joint rollback allow historical discrimination to contribute more reliably to identity continuation.

LIC extends identity continuation beyond track retirement. Adding LIC to HDA improves HOTA, AssA, and IDF1 by 0.304, 0.671, and 0.634 points, respectively. With CIV retained, LIC still provides additional gains of 0.263 HOTA, 0.596 AssA, and 0.564 IDF1 points, while DetA remains nearly unchanged. CHIR-MOT (standard), with all three mechanisms enabled, achieves the highest HOTA, AssA, and IDF1 in the table. Discrimination and verification within the candidate set thus work together with post-retirement continuation to improve final identity continuity.

\begin{table}[!htbp]
\centering
\caption{Core-mechanism ablation on VT-MOT with PFTrack detections. All configurations share the same appearance foundation; RCA-MOT denotes its original complete implementation.}
\label{tab:3}
\begingroup
\singlespacing
\normalsize
\setlength{\tabcolsep}{2.5pt}
\renewcommand{\arraystretch}{1.08}
\begin{tabular}{@{}lrrrrrr@{}}
\toprule
Configuration & HOTA $\uparrow$ & DetA $\uparrow$ & AssA $\uparrow$ & MOTA $\uparrow$ & MOTP $\uparrow$ & IDF1 $\uparrow$ \\
\midrule
RCA-MOT & 45.042 & 39.143 & 53.055 & 41.791 & 74.069 & 57.108 \\
HDA & 46.439 & 40.915 & 54.143 & 43.320 & 74.110 & 58.292 \\
HDA+CIV & 46.705 & 40.830 & 54.843 & 43.154 & \textbf{74.121} & 59.038 \\
HDA+LIC & 46.743 & \textbf{40.917} & 54.814 & \textbf{43.329} & 74.110 & 58.926 \\
CHIR-MOT (standard) & \textbf{46.968} & 40.828 & \textbf{55.439} & 43.163 & \textbf{74.121} & \textbf{59.602} \\
\bottomrule
\end{tabular}
\endgroup
\end{table}

\subsection{Analysis of HDA Association Scope}
\label{subsec:4.4}

Prior work such as HAT \cite{ref9} constructs discriminative transformations from trajectory histories, sharing a related historical discrimination structure with HDA. To evaluate our design, Table~\ref{tab:4} compares HDA with task-adapted HAT through the fused-stream interface and with Global HDA, which applies historical costs across the complete candidate graph to examine the role of reliable-match protection. HDA achieves 46.439 HOTA and 58.292 IDF1, exceeding task-adapted HAT's 44.285 and 54.339, respectively; it also improves over Global HDA by 0.263 HOTA and 0.535 IDF1 points. These comparisons support HDA's overall design; the controlled comparison with Global HDA specifically supports reliable-match protection and residual reassignment. A same-state event audit further finds negative net corrections by Global HDA in two protected-match groups with larger cost gaps, supporting reliable-match preservation and focused resolution of residual competition. Supplementary Section S3 provides the complete audit.

\begin{table}[!htbp]
\centering
\caption{Historical association comparison on VT-MOT with PFTrack detections. Task-adapted HAT implements related historical discriminative computation for the current task. The direct controlled comparison between Global HDA and HDA examines association scope, with CIV and LIC disabled in both.}
\label{tab:4}
\begingroup
\singlespacing
\normalsize
\setlength{\tabcolsep}{2.5pt}
\renewcommand{\arraystretch}{1.08}
\begin{tabular}{@{}lrrr@{}}
\toprule
Configuration & HOTA $\uparrow$ & AssA $\uparrow$ & IDF1 $\uparrow$ \\
\midrule
RCA-MOT & 45.042 & 53.055 & 57.108 \\
Task-adapted HAT & 44.285 & 49.656 & 54.339 \\
Global HDA & 46.176 & 53.521 & 57.757 \\
HDA & \textbf{46.439} & \textbf{54.143} & \textbf{58.292} \\
\bottomrule
\end{tabular}
\endgroup
\end{table}

\subsection{Mechanism Analysis and Qualitative Results}
\label{subsec:4.5}

The preceding comparisons establish how each configuration affects final tracking results. We now audit internal events offline using ground-truth (GT) identity annotations, examining where history intervenes, which changes are accepted or rolled back, and how identities are inherited after retirement. This connects the observed gains to the mechanisms of the framework. Supplementary Sections S4 and S5 expand the event definitions, accounting, and temporal-gap statistics.

\begin{figure}[!htbp]
\centering
\includegraphics[width=\linewidth,height=0.64\textheight,keepaspectratio]{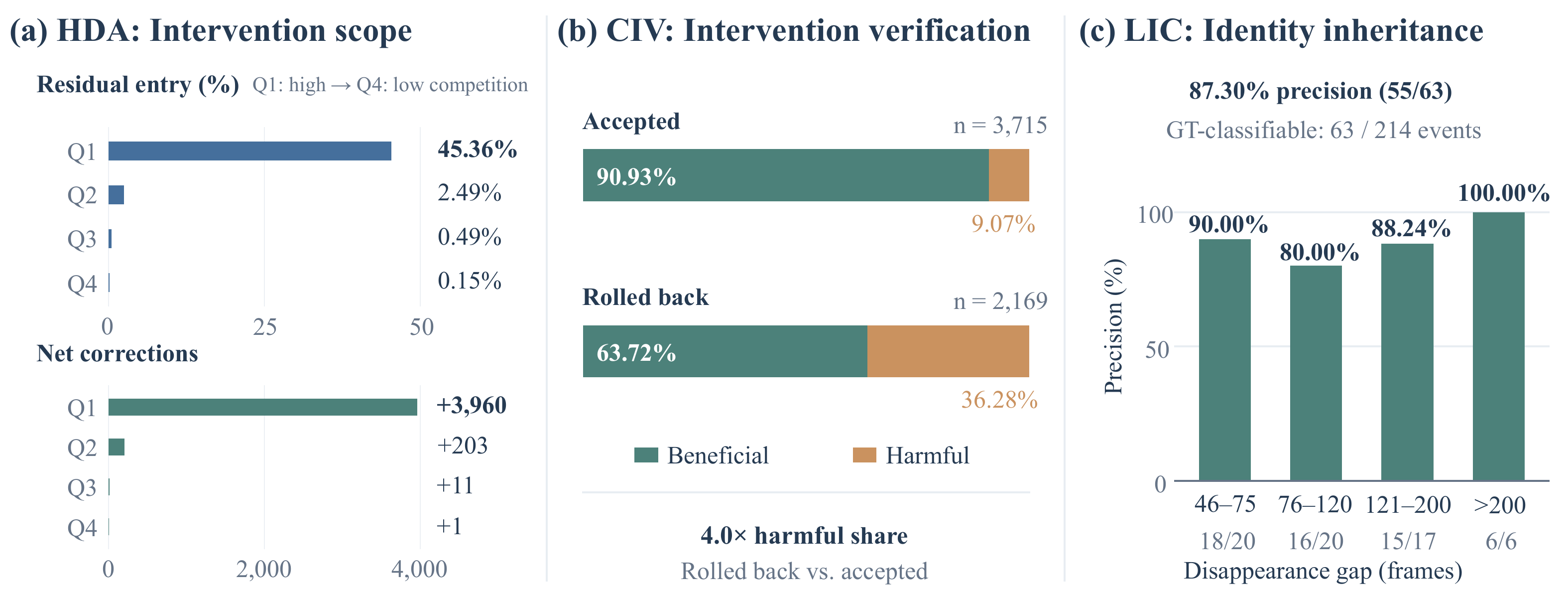}
\caption{Mechanism analysis on VT-MOT with PFTrack detections. (a) Mutually optimal, low-cost base candidates are grouped by the smaller of their raw row and column cost gaps, from strongest competition (Q1) to weakest (Q4). Residual entry rates and candidate-level net corrections are shown; net corrections equal beneficial changes minus harmful changes. (b) Beneficial/harmful composition of decisively classifiable historical changes relative to the same-state base assignment. A beneficial change replaces an incorrect base result with a correct proposal; a harmful change does the reverse. Percentages are computed separately within the accepted and rolled-back subsets, whose sizes are denoted by $n$. (c) LIC precision in the GT-classifiable subset: 55 correct among 63 classifiable events from 214 executed inheritances. Counts below bars are correct/classifiable events; the group above 200 frames contains six classifiable events.}
\label{fig:6}
\end{figure}

\lead{HDA: scope of historical intervention.}
Candidates satisfying mutual optimality and the base-distance condition are divided into four quartiles by the smaller of their row and column cost gaps. Q1 has the strongest competition and Q4 the weakest. As shown in Fig.~\ref{fig:6}(a), the rate of entry into residual historical association decreases from 45.36\% in Q1 to 0.15\% in Q4. Candidate-level net corrections are also concentrated in Q1, reaching 3,960. Historical entry and candidate corrections therefore focus on the strongest competition, directing additional discrimination toward unresolved base correspondences.

\lead{CIV: verification of historical changes.}
Fig.~\ref{fig:6}(b) compares changes that can be decisively classified as beneficial or harmful relative to the base assignment from the same state. Harmful changes account for 9.07\% of the accepted subset and 36.28\% of the rolled-back subset, approximately four times as much. Cross-branch support thus separates historical changes with different risk levels, directing the higher-risk subset toward rollback. Table~\ref{tab:3} further shows that this verification and joint restoration under one-to-one constraints improve final association quality.

\lead{LIC: identity inheritance after track retirement.}
The recorded audit contains 214 executed inheritances, with resolved GT identities at both the historical and current endpoints for 63 events: 55 are correct and 8 incorrect, giving 87.30\% precision within this classifiable subset. The remaining 151 events are left unclassified. As shown in Fig.~\ref{fig:6}(c), correct inheritances span observation gaps of 51--592 frames, with a median of 94 frames. These events support the ability of retained identity evidence to sustain identity links beyond track retirement, complementing the overall metric improvements in Table~\ref{tab:3}.

\begin{figure}[!htbp]
\centering
\includegraphics[width=\linewidth,height=0.64\textheight,keepaspectratio]{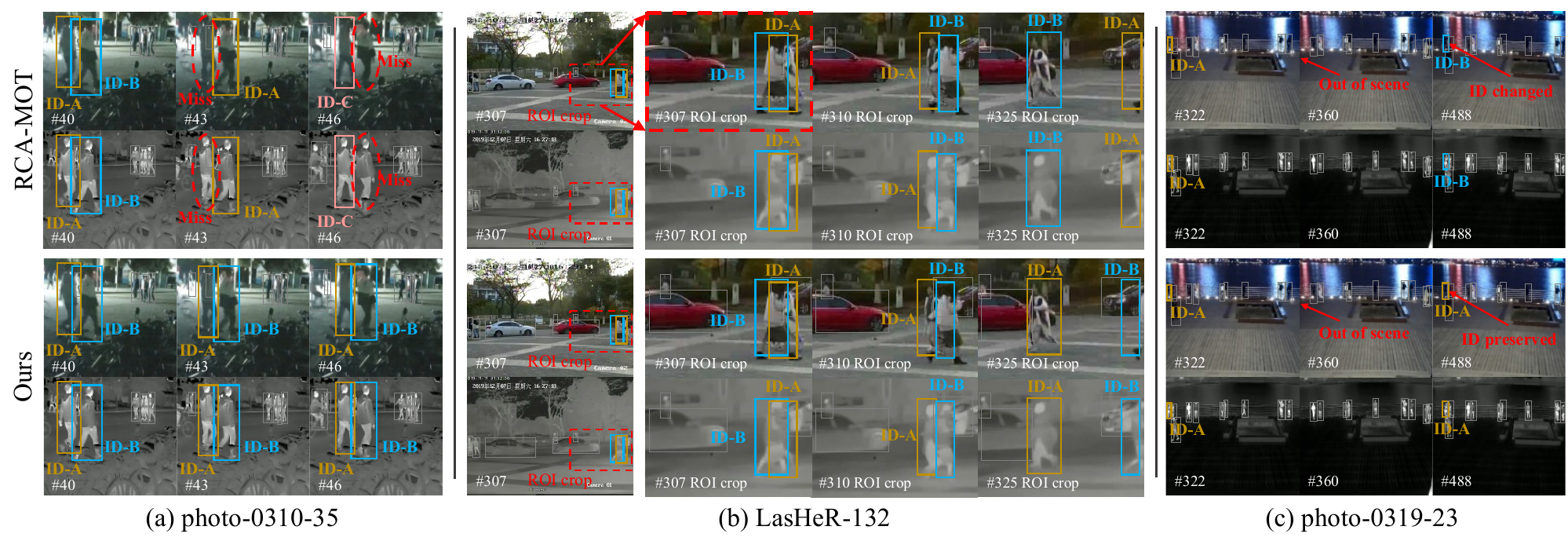}
\caption{Qualitative comparison using identical PFTrack detections and ReID weights. Synchronized RGB/IR views illustrate (a) interrupted tracking outputs and identity discontinuity, photo-0310-35; (b) identity exchange among nearby targets, LasHeR-132; and (c) identity continuation after leaving the scene, photo-0319-23. Ours denotes CHIR-MOT (standard). IDs are assigned independently by each method; continuity is compared within each result.}
\label{fig:7}
\end{figure}

\lead{Visualizing identity continuity.}
Fig.~\ref{fig:7} compares complete-system outputs in three situations. In Fig.~\ref{fig:7}(a), RCA-MOT produces interrupted tracking outputs and identity changes, whereas CHIR-MOT maintains the shown target's identity link. In Fig.~\ref{fig:7}(b), nearby targets exchange identities under RCA-MOT, while CHIR-MOT preserves their correspondences. In Fig.~\ref{fig:7}(c), a target leaves the scene and returns; RCA-MOT assigns a new identity, whereas CHIR-MOT continues the original one. These examples illustrate identity preservation under interrupted observations, target competition, and scene re-entry, consistent with the shared objective of historical discrimination, verification, and long-term continuation.

\subsection{Online Efficiency}
\label{subsec:4.6}

Historical discrimination and identity verification add computation beyond base association, making online execution cost an additional consideration. Table~\ref{tab:5} compares the standard and efficient implementations of CHIR-MOT, including an intermediate configuration without QVec to show the role of reliability-statistics vectorization within the complete acceleration. CHIR-MOT (standard) achieves 5.605 FPS. Conflict-driven routing, historical computation reuse, and the other execution optimizations raise throughput to 12.320 FPS without QVec. Enabling QVec within the execution optimizations yields the complete CHIR-MOT (efficient) at 13.633 FPS, with the same reported accuracy as the preceding stage.

The complete efficient implementation achieves 2.43 times the tracking-pipeline throughput of the standard implementation. Compared with original RCA-MOT, it increases throughput by 16.6\% while improving HOTA and IDF1 by 1.825 and 2.409 points under this online protocol. These results show that controlled historical identity reasoning improves identity association, while organizing computation around association needs effectively reduces its additional overhead. Supplementary Section S6 reports the environment, warm-up, synchronization, frame accounting, and diagnostic stage times.

\begin{table}[!htbp]
\centering
\caption{Online efficiency and accuracy on all 120 VT-MOT test sequences (83,027 frames) using one V100 GPU. Timing includes decoding, online ReID, and reliability computation, but excludes detector inference. FPS is averaged over three complete timing runs. Accuracy in each row is evaluated from the corresponding online outputs; w/o QVec is an intermediate configuration of the efficient implementation.}
\label{tab:5}
\begingroup
\singlespacing
\normalsize
\setlength{\tabcolsep}{2.5pt}
\renewcommand{\arraystretch}{1.08}
\begin{tabular}{@{}lrrr@{}}
\toprule
Configuration & HOTA $\uparrow$ & IDF1 $\uparrow$ & Pipeline FPS $\uparrow$ \\
\midrule
RCA-MOT & 45.041 & 57.108 & 11.697 \\
CHIR-MOT (standard) & \textbf{46.953} & \textbf{59.584} & 5.605 \\
CHIR-MOT (efficient, w/o QVec) & 46.866 & 59.517 & 12.320 \\
CHIR-MOT (efficient) & 46.866 & 59.517 & \textbf{13.633} \\
\bottomrule
\end{tabular}
\endgroup
\end{table}

\section{Conclusion}
\label{sec:conclusion}

This work presents CHIR-MOT, a controlled historical identity reasoning framework that connects current association with identity continuation after track retirement. Its central principle is to coordinate the discriminative role, revision authority, and retention period of historical evidence, allowing additional discrimination to influence identity decisions when sufficiently supported and keeping informative appearance accessible beyond the termination of a motion track. Using existing detections and ReID weights, experiments across two benchmarks and two detection sources demonstrate consistent improvements in identity association; Efficient HDA further enables the efficient implementation to achieve 2.43 times the tracking-pipeline throughput of the standard implementation while maintaining nearly unchanged tracking accuracy. These findings support organizing historical appearance around identity continuation: coordinating when evidence intervenes, how it is verified, and how long it persists translates the discriminative capacity of existing multimodal representations into more reliable and efficient identity continuity. Reliance on retained appearance motivates future study of identity-memory maintenance under larger cross-modal appearance changes.

\begin{samepage}
\section*{CRediT authorship contribution statement}
\textbf{Bingyang Wang:} Conceptualization, Methodology, Software, Investigation, Validation, Formal analysis, Visualization, Writing -- original draft, Writing -- review \& editing.
\textbf{Jiazuo Yu:} Writing -- review \& editing.
\textbf{Lihe Zhang:} Supervision.
\textbf{Huchuan Lu:} Supervision, Resources, Funding acquisition.
\textbf{You He:} Supervision.\par
\end{samepage}

\section*{Declaration of competing interests}
The authors declare that they have no known competing financial interests or personal relationships that could have appeared to influence the work reported in this paper.

\section*{Funding}
This work was supported by the National Natural Science Foundation of China [grant numbers 62441231 and 62293542]; the Liaoning Province Science and Technology Plan [grant number 2023JH26/10200016]; the Dalian City Science and Technology Innovation Fund [grant number 2023JJ11CG001]; and the Ningbo Key R\&D Project [grant number 2025Z039].

\section*{Data availability}
This study uses the VT-MOT and UniRTL datasets described in their original publications~\cite{ref1,ref2}. Access is governed by the respective dataset providers.

\section*{Declaration of generative AI and AI-assisted technologies in manuscript preparation}
ChatGPT (OpenAI) was used to assist with manuscript organization and English language editing. The authors are responsible for verifying the content and for the scientific claims and results in the final manuscript.

\clearpage
\setcounter{section}{0}
\setcounter{table}{0}
\setcounter{figure}{0}
\setcounter{equation}{0}
\renewcommand{\theHsection}{supp.\arabic{section}}
\renewcommand{\theHtable}{supp.\arabic{table}}
\renewcommand{\theHfigure}{supp.\arabic{figure}}
\renewcommand{\theHequation}{supp.\arabic{equation}}
\renewcommand{\thesection}{S\arabic{section}}
\renewcommand{\thesubsection}{S\arabic{section}.\arabic{subsection}}
\renewcommand{\thetable}{S\arabic{table}}
\renewcommand{\thefigure}{S\arabic{figure}}
\renewcommand{\theequation}{S\arabic{equation}}
\floatstyle{plain}
\newfloat{algorithm}{htbp}{loa}
\floatname{algorithm}{Algorithm}
\renewcommand{\thealgorithm}{S\arabic{algorithm}}
\begin{center}
{\fontsize{14}{17}\selectfont\textbf{Supplementary Material}}\par\medskip
{\fontsize{12}{15}\selectfont Controlled Historical Identity Reasoning for RGB--Infrared Multi-Object Tracking}\par\medskip
{\fontsize{8}{10}\selectfont Bingyang Wang, Jiazuo Yu, Lihe Zhang, Huchuan Lu, You He}
\end{center}

\noindent This document provides additional implementation and evaluation details for CHIR-MOT. Section S1 describes appearance states, the online procedure, and core settings; Section S2 explains Efficient HDA; Section S3 supplements historical association comparisons and sequence-level analysis; Section S4 defines the historical intervention audits in the main manuscript; Section S5 details long-term identity continuation and its event audit; and Section S6 describes online efficiency evaluation. Main-manuscript sections, tables, and figures are explicitly identified as such; supplementary items carry an S prefix.
\section{Implementation and Online Procedure}
\label{supp:implementation}

\lead{Appearance foundation and experiment inputs.}
CHIR-MOT adopts RCA-MOT's RGB-specific, infrared-specific, and fused descriptors, observation-level reliability estimates, and reliability-regulated track references~\cite{ref3}. The additional historical identity reasoning operates at inference time without ReID retraining. Within each detection setting, CHIR-MOT uses the same detections, detection scores, and ReID weights as RCA-MOT. Controlled association experiments on all 120 VT-MOT test sequences~\cite{ref1} use fixed cached descriptors and reliability inputs. Online efficiency evaluation computes these quantities from images, following the protocol in Section~\ref{supp:timing}.

\lead{Appearance states and their roles.}
Table~\ref{tab:states} distinguishes the three appearance states. Track references support current appearance comparisons, active histories construct discriminative transformations, and retired identity prototypes identify returning targets. These states serve comparison, discrimination, and continuation, respectively: protecting a track's current match does not exclude its history from discriminative fitting, and retaining a retired identity does not return its obsolete motion state to regular association.

\begin{table}[!htbp]
\centering
\caption{Appearance states used by CHIR-MOT. Each decision uses only observations already available.}
\label{tab:states}
\begingroup\singlespacing\normalsize
\setlength{\tabcolsep}{3pt}
\begin{tabular}{@{}p{0.27\linewidth}p{0.31\linewidth}p{0.35\linewidth}@{}}
\toprule
State & Construction & Role\\
\midrule
Track reference & Reliability-regulated smoothed descriptor & Base association and transformed comparison\\
Active history & Bounded observation queue in each branch & Fit the historical comparison space\\
Retired identity prototypes & Lifetime-mean, recent, and high-quality branch prototypes & Retrieve an identity for a new motion track\\
\bottomrule
\end{tabular}
\endgroup
\end{table}

\lead{Order of association and state updates.}
Algorithm~\ref{alg:online} summarizes identity decisions within the online loop. HDA and CIV use the same pre-association state; the shadow assignment supplies a verification reference without changing track states. Verified residual matches are merged with protected matches before track states are updated. The surrounding motion association and unmatched-track handling follow the underlying tracker. LIC uses a separate identity bank to retrieve historical identities for eligible new tracks, with confirmation completed before their first normal output.

\begin{algorithm}[!htbp]
\caption{Historical identity reasoning within the online tracking loop.}
\label{alg:online}
\begin{minipage}{\linewidth}
\normalsize\singlespacing
\textbf{Inputs:} current detections and branch descriptors/reliability; pre-association track states; active histories; retired-identity bank.\par\smallskip
\begin{enumerate}\setlength{\itemsep}{0.4em}
\item Compute base branch costs and the reliability-aware base assignment.
\item Select protected base matches using matching cost, mutual optimality, raw row/column gaps, and cross-branch support.
\item Remove the detection rows and track columns of protected pairs to form the residual candidate sets.
\item If both residual sides are nonempty, generate the historical proposal through standard HDA or the Efficient HDA route.
\item Compute the read-only base shadow on the same residual candidates and pre-association state.
\item Identify detections with changed association outcomes and verify the proposed identities using historical branch votes.
\item Partition the union of proposal and shadow edges into connected matching components; restore the complete shadow matching in any component containing an unsupported change.
\item Merge verified residual matches with protected pairs and complete the underlying tracker's remaining association and track-management operations.
\item Update track and appearance states from accepted observations, and retain eligible retired identities in the separate bank.
\item For an eligible new track, retrieve and confirm a historical identity using observations available so far; resolve competing requests before inheritance.
\item At first normal output, use the confirmed historical ID or the newly allocated ID. Preserve motion and short-term appearance states initialized from current observations, and fix the output ID thereafter.
\end{enumerate}
\textbf{Output:} current tracking results and updated states for subsequent frames.
\end{minipage}
\end{algorithm}

\lead{Core settings.}
Table~\ref{tab:core_settings} reports the canonical HDA/LIC parameters used for the main results. Here, $\alpha_H$ blends original and historically projected distances within each branch, whereas $\lambda$ blends aggregated base and historical costs after reliability processing. They act at the branch-comparison and residual-assignment levels, respectively.

\begin{table}[!htbp]
\centering
\caption{Canonical HDA/LIC core settings used for the main results. PFTrack and YOLO-RGBT identify the detection source. The 45-frame motion-track retirement setting is inherited from RCA-MOT.}
\label{tab:core_settings}
\begingroup\singlespacing\normalsize
\setlength{\tabcolsep}{2.5pt}
\renewcommand{\arraystretch}{1.12}
\begin{tabular}{@{}lrrrr@{}}
\toprule
Parameter & \shortstack{VT-MOT\\PFTrack} & \shortstack{VT-MOT\\YOLO-RGBT} & \shortstack{UniRTL\\PFTrack} & \shortstack{UniRTL\\YOLO-RGBT}\\
\midrule
HDA FIFO length & 60 & 60 & 60 & 60\\
Protection gap $\tau_m$ & 0.0375 & 0.025 & 0.075 & 0.075\\
Branch mixture $\alpha_H$ & 0.90 & 0.90 & 0.90 & 0.90\\
Outer mixture $\lambda$ & 0.50 & 0.50 & 0.50 & 0.50\\
Retirement $T_{\mathrm{lost}}$ & 45 & 45 & 45 & 45\\
Recent window $K_r$ & 5 & 5 & 5 & 5\\
High-quality $K_q$ & 8 & 8 & 5 & 5\\
Retrieval distance $\tau_L$ & 0.40 & 0.45 & 0.45 & 0.45\\
Retrieval gap $\delta_L$ & 0.065 & 0.065 & 0.050 & 0.065\\
Confirmation count & 1 & 1 & 1 & 1\\
\bottomrule
\end{tabular}
\endgroup
\end{table}

Motion retirement uses \texttt{max\_age=45}, whereas long-term identity memory uses \texttt{ltm\_max\_gap=$10^9$}, imposing no effective temporal expiration over the evaluated sequences. The former determines when a motion track leaves active tracking, and the latter controls the temporal validity of retired identity records; 45 frames is not the maximum retention period of identity prototypes.

HDA protection uses raw top-1/top-2 base-cost gaps without additional normalization. CIV requires at least two historical branches to support a proposed identity. LIC requires at least two branches to support the same retired identity under the retrieval gates, followed by one valid confirmation before first normal output.

\lead{Additional computational settings.}
Table~\ref{tab:settings} lists settings used in historical fitting and execution. In the VT-MOT--PFTrack efficiency evaluation, standard and efficient share the core parameters in Table~\ref{tab:core_settings}; the efficient implementation reduces computation through routing, historical reuse, and execution optimizations.

\begin{table}[!htbp]
\centering
\caption{Historical-fitting and execution settings.}
\label{tab:settings}
\begingroup\singlespacing\normalsize
\setlength{\tabcolsep}{3pt}
\begin{tabular}{@{}p{0.73\linewidth}r@{}}
\toprule
Quantity & Setting\\
\midrule
Temporal decay for historical samples, $\rho$ & 0.9\\
Selected feature dimensions before projection & 256\\
Projection refitting interval (frames) & 5\\
Minimum historical branch support & 2\\
Minimum usable history observations & 2\\
Local-context box expansion for QVec & 1.8\\
\bottomrule
\end{tabular}
\endgroup
\end{table}

\section{Computational Details of Efficient HDA}
\label{supp:efficient}

Efficient HDA organizes computation around the historical reasoning required by current association. Conflict-driven routing selects the proposal-generation path, historical reuse avoids repeated model construction, compact solution reduces necessary fitting costs, and batching and overlapping execution reduce fragmented calls and waits. The resulting proposal still undergoes CIV, as defined in main Section~3.2, before track updates.

\lead{Weighted historical statistics.}
For branch $b$, let $\mathcal H_{i,b}^{<t}=\{\mathbf h_{i,b}^{(k)}\}_{k=1}^{L_i}$ contain the valid queued observations of track $i$, ordered from old to new. Weights $\omega_{i,k}=\rho^{L_i-k+1}$ emphasize recent observations. Let $W_i=\sum_k\omega_{i,k}$, and denote the weighted track and global means by $\boldsymbol\mu_{i,b}$ and $\boldsymbol\mu_b$. The between-class scatter is
\begin{equation}
\mathbf S_b^{\mathrm{between}}=\sum_i W_i(\boldsymbol\mu_{i,b}-\boldsymbol\mu_b)(\boldsymbol\mu_{i,b}-\boldsymbol\mu_b)^\top.
\end{equation}
Discriminative fitting uses feature statistics after selection and standardization, with regularized within-class scatter to mitigate instability from finite histories. Compatible per-class statistics, Gram matrices, energies, and traces are reused during reconstruction. A branch without sufficient history or a stable transformation falls back to its base appearance cost.

\lead{Conflict-driven routing and historical reuse.}
Routing selects how a historical association proposal is generated from the residual candidates. The five tests in main Section~3.1 assess local competition, base-candidate separation, support from at least two branches, historical cost improvement, and usable recent history. The lightweight proposal is used only when all tests pass; otherwise, the standard HDA procedure is retained. Routing does not change base-match protection or replace CIV: the selected proposal is verified before any associated track-state update.

Historical reuse separately checks whether an existing discriminative model remains usable. Before complete history matrices are constructed, the implementation checks a cache signature containing track identifiers and valid-history counts, together with the refitting schedule. The cache retains selected dimensions, standardization statistics, projection, signature, and fitting timestamp. When a full queue replaces an observation without changing its length, its signature can remain unchanged; periodic refitting limits the resulting reuse interval. Routing reduces unnecessary full proposal computation, while caching reduces repeated model construction.

\lead{Compact discriminant solution.}
The low-rank between-class scatter permits a smaller eigenproblem. Write $\mathbf S_b^{\mathrm{between}}=\mathbf U_b\mathbf U_b^\top$ and factor the regularized within-class scatter as $\widetilde{\mathbf S}_b^{\mathrm{within}}=\mathbf L_b\mathbf L_b^\top$. Whitening gives
\begin{equation}
\mathbf L_b^{-1}\mathbf S_b^{\mathrm{between}}\mathbf L_b^{-\top}=\mathbf B_b\mathbf B_b^\top,
\qquad \mathbf B_b=\mathbf L_b^{-1}\mathbf U_b.
\end{equation}
Its nonzero eigenvalues can be obtained from the smaller Gram matrix $\mathbf B_b^\top\mathbf B_b=\mathbf Q_b\boldsymbol\Lambda_b\mathbf Q_b^\top$. Recovering the whitened basis and applying inverse whitening yields
\begin{equation}
\mathbf P_b=\mathbf L_b^{-\top}\mathbf B_b\mathbf Q_b\boldsymbol\Lambda_b^{-1/2}.
\end{equation}
Here, $N_{\mathrm{cls}}$ is the number of valid identity classes, and the informative rank is at most $N_{\mathrm{cls}}-1$. Only valid positive eigenvalues are used. Failed Cholesky factorization, non-finite values, invalid dimensions, or an invalid recovered basis trigger the full solver.

The compact and full solvers target the same discriminative criterion. The complete efficient implementation also includes proposal routing, so its final assignments need not be identical to those of standard CHIR-MOT; main Table~5 reports their measured accuracy.

\lead{Grouped distance computation.}
Protected tracks can still contribute to historical fitting, but historical comparison matrices need only cover residual candidates. After current detections and track references undergo the same transformation, row-normalized feature matrices compute cosine distances in batches. Compatible base comparisons and LIC prototype retrieval also use grouped matrix operations to reduce per-candidate calls.

\lead{Reliability-statistics vectorization and causal execution.}
QVec accelerates RCA-MOT's existing regional statistics through integral-image rectangle sums. For normalized grayscale intensities, let $R_A$ and $R_{2,A}$ be the intensity and squared-intensity sums in a region of area $A$. Then
\begin{equation}
\mu_A=R_A/A,\qquad
\sigma_A=\sqrt{\max\{R_{2,A}/A-\mu_A^2,0\}}.
\end{equation}
Subtracting target-region sums from expanded-context sums gives local-background statistics. Batched indexing supplies target and background means and standard deviations to RCA-MOT's original reliability formulas.

The frontend also batches RGB/IR crop encoding and consolidates device transfers. Next-frame preparation that is independent of the current tracking state can overlap current-frame track updates, while output at frame $t$ uses only observations available through $t$. Because some operations overlap, diagnostic stage times need not add to the complete pipeline's measured wall-clock time.

\section{Historical Association Comparisons and Sequence Variation}
\label{supp:comparisons}

\lead{Comparison settings.}
HAT~\cite{ref9} constructs discriminative transformations from trajectory histories, sharing a related computational structure with HDA's historical discrimination. To evaluate the proposed design, main Table~4 compares HDA with HAT adapted to the current task through the fused-stream interface.

Global HDA additionally examines the scope of historical association in our method. It applies mixed historical costs to the complete candidate graph, whereas HDA protects reliable base matches and reassigns only residual candidates. This comparison keeps cost construction and relevant parameters fixed, with CIV and LIC disabled in both configurations, to examine reliable-match protection and residual reassignment. The two complete runs subsequently develop their own trajectory states and histories.

\lead{Sequence-level differences.}
To complement the pooled TrackEval results in main Table~4, define the paired difference for metric $m$ on sequence $s$ as $\Delta_{s,m}=m_{\mathrm{HDA},s}-m_{\mathrm{Global},s}$. Table~\ref{tab:sequence} summarizes all 120 sequences. We use 20,000 paired sequence bootstrap resamples to obtain percentile 95\% intervals for the unweighted mean difference. These quantify the sequence macro mean, which has a different aggregation from the pooled main-manuscript metrics.

\begin{table}[!htbp]
\centering
\caption{Paired sequence differences: HDA minus Global HDA, in percentage points. Intervals describe the sequence macro mean; win/loss/tie counts are per sequence.}
\label{tab:sequence}
\begingroup\singlespacing\normalsize\setlength{\tabcolsep}{3pt}
\begin{tabular}{@{}lrrr@{}}
\toprule
Metric & Mean $\Delta$ & 95\% bootstrap interval & Win/loss/tie\\
\midrule
HOTA & $+0.417$ & $[+0.119,+0.737]$ & 66/40/14\\
AssA & $+0.767$ & $[+0.201,+1.368]$ & 64/42/14\\
IDF1 & $+0.766$ & $[+0.233,+1.339]$ & 67/38/15\\
DetA & $-0.042$ & $[-0.092,+0.005]$ & 51/55/14\\
\bottomrule
\end{tabular}\endgroup
\end{table}

\begin{figure}[!htbp]
\centering
\includegraphics[width=\linewidth]{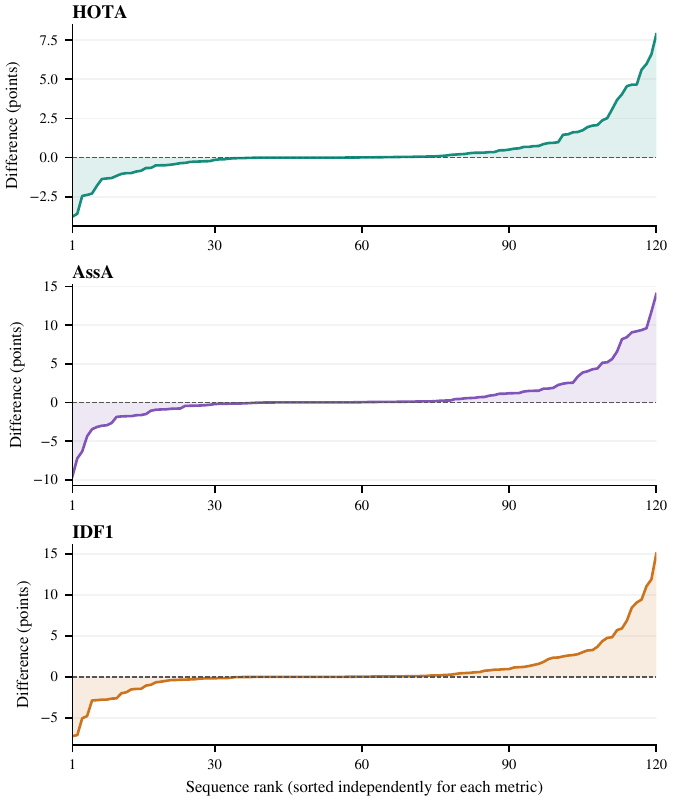}
\caption{Sorted per-sequence HDA-minus-Global-HDA differences on VT-MOT with PFTrack detections. Each panel orders its own metric independently, so the same horizontal coordinate does not identify the same sequence across panels. The zero line separates improvements from decreases. All 120 sequence pairs are included.}
\label{fig:sequence}
\end{figure}

HDA improves HOTA on 66 sequences and IDF1 on 67. Fig.~\ref{fig:sequence} shows the distribution of all sequence differences. For HOTA, omitting one sequence at a time leaves the macro mean between $+0.354$ and $+0.452$ points, indicating that its positive value does not depend on any single sequence. These sequence-level results complement the pooled performance comparison in the main manuscript.

\lead{Same-state audit of protected matches.}
To examine the local effects of global historical reassignment on reliable matches, an additional read-only Global HDA proposal is computed on pre-association states actually visited by HDA. It uses identical detections, tracks, and costs, solely for auditing, without updating the tracker.

We select 968 events where this proposal would change a protected match and divide them into four equal groups by the smaller raw row/column base-cost gap. A beneficial change replaces an incorrect base outcome with a correct proposal; a harmful change does the reverse. Equal-correctness or unclassifiable outcomes are non-decisive.

\begin{table}[!htbp]
\centering
\caption{Read-only Global HDA changes to protected matches on the same pre-association states. Net equals beneficial minus harmful; the change count includes non-decisive events.}
\label{tab:protected}
\begingroup\singlespacing\normalsize\setlength{\tabcolsep}{4pt}
\begin{tabular}{@{}lrrrr@{}}
\toprule
Raw-margin group & Changes & Beneficial & Harmful & Net\\
\midrule
$Q_1$ (smallest gap) & 242 & 55 & 30 & $+25$\\
$Q_2$ & 242 & 69 & 25 & $+44$\\
$Q_3$ & 242 & 41 & 47 & $-6$\\
$Q_4$ (largest gap) & 242 & 4 & 21 & $-17$\\
\bottomrule
\end{tabular}\endgroup
\end{table}

The two larger-gap groups have negative net corrections, showing that global historical reassignment can disrupt sufficiently supported correspondences and providing local behavioral support for reliable-match protection. This audit includes only protected matches that Global HDA would change. Its population, quartile boundaries, and counts are separate from the candidate-level analysis in main Fig.~6(a).

\section{Definitions of the Main Historical Intervention Audits}
\label{supp:interventions}

This section corresponds to main Fig.~6(a,b), defining the statistics for HDA intervention scope and CIV verification behavior. GT identity annotations are used only for offline analysis and never enter online association or verification.

\lead{Candidate-level HDA intervention.}
Main Fig.~6(a) starts from candidates satisfying mutual optimality and the base-distance condition. Competition is measured by the smaller raw row/column gap, $s_{ji}=\min(m_j^r,m_i^c)$. Smaller values indicate stronger competition. Quartiles are formed within this population, and we record the fraction entering residual historical association and the net corrections associated with historical changes. A beneficial change replaces an incorrect base outcome with a correct proposal, a harmful change does the reverse, and net corrections equal their count difference.

\begin{table}[!htbp]
\centering
\caption{Candidate-level statistics underlying main Fig.~6(a). Q1 has the smallest raw gaps and strongest competition.}
\label{tab:hda_entry}
\begingroup\singlespacing\normalsize\setlength{\tabcolsep}{5pt}
\begin{tabular}{@{}lrr@{}}
\toprule
Candidate group & Residual entry (\%) & Net corrections\\
\midrule
$Q_1$ & 45.36 & 3,960\\
$Q_2$ & 2.49 & 203\\
$Q_3$ & 0.49 & 11\\
$Q_4$ & 0.15 & 1\\
\bottomrule
\end{tabular}\endgroup
\end{table}

Q1 contains 4,893 beneficial and 933 harmful changes, giving 3,960 net corrections. As candidate separation increases, both historical entry and net corrections decrease, consistent with directing historical discrimination toward unresolved competition.

\lead{CIV acceptance and rollback.}
Main Fig.~6(b) compares the historical proposal with the read-only base assignment from the same pre-association state and residual candidates. CIV decides jointly for connected matching components, while diagnostics count changed detection-level events.

A beneficial event has a correct historical proposal and an incorrect base outcome; a harmful event has the reverse. Only these decisively classifiable events enter the composition denominator. Equal-correctness and unclassifiable events are excluded.

Within 3,715 decisive accepted events, 90.93\% are beneficial and 9.07\% harmful. Within 2,169 decisive rolled-back events, the corresponding proportions are 63.72\% and 36.28\%. These percentages are computed separately within accepted and rolled-back subsets, rather than over all historical proposals.

The rolled-back subset can contain beneficial changes because association changes are coupled through shared candidates. If a connected component contains an unsupported change, CIV restores its complete base assignment, potentially including an otherwise beneficial edge. This joint restoration preserves one-to-one matching; its final effect is evaluated by the complete-test-set results in main Table~3.

\section{Long-Term Identity Continuation Details and Audit}
\label{supp:lic}

\lead{Prototype retrieval and cross-branch support.}
LIC maintains lifetime-mean, recent, and high-quality prototypes independently in the RGB, infrared, and fused branches. A new track constructs query prototypes by the same rules using observations available so far. Each query prototype first selects its minimum cosine distance to a retired identity's prototypes; the identity distance is then the mean over query minima, as defined in main Section~3.3.

Each branch compares distinct retired identities independently. It supports the nearest identity only if the minimum identity distance passes the threshold and the raw gap between the best and second-best identities meets the competitive-margin requirement. This gap compares distinct retired identities, rather than prototypes within one identity. At least two branches must support the same historical identity.

\lead{Pre-output confirmation and identity inheritance.}
The reported configurations require one valid pre-output confirmation. Query prototypes use observations already available to the new track at query time, and confirmation must finish before first normal output. If multiple new tracks request the same historical identity, their mean distance and competitive margin over supporting branches determine request priority; only the winning request is retained.

Successful confirmation transfers only the historical output ID. The receiving track's motion and short-term appearance states remain initialized from current observations. If confirmation is not completed before first normal output, the newly allocated ID is used. The output ID is fixed after first output. Historical appearance thereby links successive motion tracks while preserving independent initialization of current motion and avoiding changes to already emitted labels.

\lead{Executed inheritance records.}
The dedicated audit uses the same standard CHIR-MOT outputs as the cached-input core ablation: 46.968 HOTA, 55.439 AssA, and 59.602 IDF1 on VT-MOT with PFTrack detections.

An executed event is an actual inheritance of a retired output ID by a receiving track before first normal output. The recorded audit distinguishes events with resolved GT identity labels at both the historical source and current receiving endpoints from events recorded as unclassified. For the 63 events with both endpoint labels resolved, equal GT identities indicate correct inheritance and different GT identities indicate incorrect inheritance; numerical tracker IDs do not determine correctness. Table~\ref{tab:lic_events} retains the audit's separate historical-endpoint and current-endpoint unclassified categories. These records describe executed ID transfers, while main Table~3 evaluates LIC's overall effect on tracking.

\begin{table}[!htbp]
\centering
\caption{Dedicated audit of executed LIC inheritances. Classifiable and unclassified subsets partition the complete execution population.}
\label{tab:lic_events}
\begingroup\singlespacing\normalsize\setlength{\tabcolsep}{5pt}
\begin{tabular}{@{}lr@{}}
\toprule
Audit outcome & Events\\
\midrule
Correct inheritance & 55\\
Incorrect inheritance & 8\\
Historical identity unclassified & 120\\
Current identity unclassified & 31\\
\midrule
GT-classifiable subtotal & 63\\
Unclassified subtotal & 151\\
All executed inheritances & 214\\
\bottomrule
\end{tabular}\endgroup
\end{table}

Precision among the 63 GT-classifiable executions is $55/63=87.30\%$. The remaining 151 events are left unclassified. This proportion describes precision within the classifiable execution subset, rather than correctness over all executions or identity-recovery recall over all returning targets. GT classification is used only for offline auditing and does not participate in LIC decisions.

\lead{Temporal span of identity inheritance.}
Table~\ref{tab:lic_gaps} corresponds to main Fig.~6(c). Correct inheritances span observation gaps of 51--592 frames, with a median of 94 and a mean of 126.53. The eight incorrect inheritances span 53--171 frames, with a median of 104 and a mean of 104.50. Temporal gaps follow the target-disappearance intervals recorded in the dedicated event audit.

\begin{table}[!htbp]
\centering
\caption{Temporal-gap groups within the 63 GT-classifiable LIC inheritances. Precision is computed within each classifiable subgroup.}
\label{tab:lic_gaps}
\begingroup\singlespacing\normalsize\setlength{\tabcolsep}{3pt}
\begin{tabular}{@{}lrrrr@{}}
\toprule
Gap (frames) & Correct & Incorrect & Classifiable & Precision (\%)\\
\midrule
46--75 & 18 & 2 & 20 & 90.00\\
76--120 & 16 & 4 & 20 & 80.00\\
121--200 & 15 & 2 & 17 & 88.24\\
$>200$ & 6 & 0 & 6 & 100.00\\
\midrule
All & 55 & 8 & 63 & 87.30\\
\bottomrule
\end{tabular}\endgroup
\end{table}

No classifiable event has a gap below 46 frames. The six correct events beyond 200 frames demonstrate continuation across substantial interruptions; this small subgroup is not used to infer a general precision trend with gap duration.

Main Table~3 provides the overall performance evidence for LIC: adding LIC to HDA+CIV improves HOTA by 0.263, AssA by 0.596, and IDF1 by 0.564 points, while DetA changes from 40.830 to 40.828. This audit describes the executed inheritances and their temporal spans, complementing the complete-test-set results.

\section{Online Efficiency Protocol and Measurements}
\label{supp:timing}

\lead{Environment and implementation configurations.}
Online timing uses one CUDA-visible NVIDIA Tesla V100-SXM2-16GB GPU. The host has dual Intel Xeon Silver 4214R CPUs; other installed GPUs do not participate in parallel evaluation. The recorded software environment is Python 3.7.16, PyTorch 1.13.1+cu117, CUDA runtime 11.7, cuDNN 8.5.0, and NVIDIA driver 570.124.06.

Standard and efficient denote the two complete CHIR-MOT implementations in the main manuscript. The efficient configuration without QVec is an intermediate stage for analyzing execution optimization, rather than an additional final method. Enabling QVec does not change that stage's routing conditions.

\lead{Frame set and timing scope.}
Every configuration processes the same 120 VT-MOT test sequences, totaling 83,027 frames: 80,420 with detections and 2,607 without detections. All configurations use fixed PFTrack detections.

Timing includes image reading and decoding, online ReID and reliability computation, association, and track updates. Detector inference, warm-up, result writing, and metric evaluation are excluded. Frame accounting covers the complete manifest, including frames without detections. The FPS in main Table~5 therefore measures tracking-pipeline throughput with online appearance processing, rather than complete-system speed including detector inference.

\lead{Warm-up and synchronization.}
Each configuration undergoes three complete timing runs. Before sequence timing, the efficient implementation warms the frontend/GPU with 16 active frames from the first sequence, performing decoding and ReID inference rather than complete tracker warm-up. The baseline measurements likewise exclude their recorded 16-frame warm-up. Timed processing covers the full evaluation frame set.

Sequence wall times use \texttt{time.perf\_counter()} bracketed by CUDA synchronization. For run $r$, the full-set throughput and its three-run arithmetic mean are
\begin{equation}
\begin{aligned}
\mathrm{FPS}_r&=\frac{\sum_{s=1}^{120}N_s}{\sum_{s=1}^{120}T_{s,r}},
\qquad r\in\{1,2,3\},\\
\overline{\mathrm{FPS}}&=\frac{1}{3}\sum_{r=1}^{3}\mathrm{FPS}_r,
\qquad\sum_{s=1}^{120}N_s=83{,}027.
\end{aligned}
\end{equation}
Here, $N_s$ is the sequence frame count and $T_{s,r}$ is its measured wall duration in run $r$. The reported pipeline FPS is $\overline{\mathrm{FPS}}$. Complete pipeline time is measured directly rather than reconstructed by adding potentially overlapping stage times.

\lead{Measurements.}
Table~\ref{tab:runtime} supplements main Table~5 with diagnostic stage measurements. Stage times identify where optimizations act, while pipeline FPS measures overall execution throughput. Accuracy is evaluated independently from the corresponding online outputs of each configuration.

\begin{table}[!htbp]
\centering
\caption{Online measurements underlying main Table~5. Stage means are diagnostic, and the corresponding operations can overlap. Pipeline FPS is the arithmetic mean over three complete timing runs; it includes decoding and online appearance processing but excludes detector inference.}
\label{tab:runtime}
\begingroup\singlespacing\normalsize\setlength{\tabcolsep}{3pt}
\begin{tabular}{@{}lrrr@{}}
\toprule
Configuration & \shortstack{Tracker\\(ms/frame)} & \shortstack{Frontend\\(ms/frame)} & \shortstack{Pipeline\\FPS}\\
\midrule
RCA-MOT & 6.872 & 71.043 & 11.697\\
\addlinespace[3pt]
\shortstack[l]{CHIR-MOT\\(standard)} & 98.171 & 72.172 & 5.605\\
\addlinespace[3pt]
\shortstack[l]{CHIR-MOT\\(efficient, w/o QVec)} & 24.567 & 65.483 & 12.320\\
\addlinespace[3pt]
\shortstack[l]{CHIR-MOT\\(efficient)} & 24.917 & 61.011 & 13.633\\
\bottomrule
\end{tabular}\endgroup
\end{table}

Historical computation and execution optimizations reduce tracker time from 98.171 to 24.567 ms/frame before QVec. Adding QVec reduces frontend time from 65.483 to 61.011 ms/frame and raises throughput from 12.320 to 13.633 FPS. The complete efficient implementation achieves $13.633/5.605\approx2.43$ times standard throughput.

HOTA and IDF1 change from 46.953 and 59.584 in standard to 46.866 and 59.517 in efficient, remaining nearly unchanged. Relative to RCA-MOT under the same online protocol, efficient improves HOTA by 1.825 and IDF1 by 2.409 points, with 16.6\% higher throughput.

The controlled ablation uses fixed cached inputs, whereas efficiency evaluation computes appearance inputs online. Each reports actual results under its own protocol; the speed and accuracy in each row of main Table~5 always correspond to the same online configuration.

\end{document}